\PassOptionsToPackage{hyperfootnotes=false}{hyperref}
\documentclass[a4paper,fleqn]{cas-sc}

\usepackage[authoryear,longnamesfirst]{natbib}
\usepackage{placeins}

\def\tsc#1{\csdef{#1}{\textsc{\lowercase{#1}}\xspace}}
\tsc{WGM}
\tsc{QE}
\tsc{EP}
\tsc{PMS}
\tsc{BEC}
\tsc{DE}

\begin{document}
\let\WriteBookmarks\relax
\def\floatpagepagefraction{1}
\def\textpagefraction{.001}
\shorttitle{Temporal Encoder Selection for Attention-Based Multivariate Sensor Data Imputation}
\shortauthors{Ammara Laeeq et~al.}

\title [mode = title]{Temporal Encoder Selection for Attention-Based Multivariate Sensor Data Imputation: Accuracy, Robustness, and Computational Complexity}                      
\tnotemark[1]

\tnotetext[1]{This work has been funded by the research project "Community SuDS Innovation Accelerator", as part of the Flood and Coastal Resilience Innovation Programme (FCRIP) by Environmental Agency (EA), UK.}

\author[1]{Ammara Laeeq}[orcid=0009-0007-6665-1059]
\cormark[1]
\ead{A.Laeeq@tees.ac.uk}
\credit{Conceptualization, Methodology, Software, Investigation, Formal Analysis, Validation, Visualisation, Writing - Original draft preparation, Writing - Review and editing}

\author[1]{Jie Li}
\ead{Jie.Li@tees.ac.uk}
\credit{Funding acquisition, Supervision, Conceptualization, Methodology, Formal Analysis, Validation, Writing - Review and editing}

\author[1]{Usman Adeel}
\ead{U.Adeel@tees.ac.uk}
\credit{Funding acquisition, Supervision, Conceptualization, Methodology, Formal Analysis, Validation, Writing - Review and editing}

\author[2]{Muhammad Laeeq Aslam}[orcid=0000-0002-1849-4606]
\ead{Muhammad.Aslam@tees.ac.uk}
\credit{Conceptualization, Methodology, Formal Analysis, Validation, Writing - Review and editing}

\affiliation[1]{organization={School of Computing, Engineering \& Digital Technologies, Teesside University}, 
                city={Middlesbrough},
                postcode={TS1 3BX}, 
                country={UK}}

\affiliation[2] {organization={Teesside University London, Queen Elizabeth Olympic Park (Here East)}, 
                city={London},
                postcode={E15 2GW}, 
                country={UK}}
\cortext[cor1]{Corresponding author}

\begin{abstract}
Missing data remains a significant challenge in Internet of Things (IoT)-based environmental monitoring systems, where sensor failures, communication interruptions, and maintenance constraints frequently result in incomplete time-series observations. Although attention-based hybrid deep learning architectures have demonstrated strong performance for time-series imputation, the relative contributions of temporal encoders and attention mechanisms remain insufficiently understood. This study presents a controlled comparative evaluation of LSTM-, GRU-, and CNN-based temporal encoders integrated within a unified multi-head attention framework. Eleven architectural configurations were evaluated on four real-world environmental IoT datasets under missingness levels ranging from 10\% to 90\%. Performance was assessed using Root Mean Square Error (RMSE), Mean Absolute Error (MAE), and coefficient of determination, parameter count, and FLOPs. Results show that shallow CNN encoders with kernel sizes of 5 or 7 can match or surpass recurrent architectures on selected datasets while reducing model complexity. In contrast, deeper CNN variants consistently degrade predictive performance and fail to provide computational advantages. GRU architectures offer modest parameter reductions but generally exhibit lower imputation accuracy than LSTM. Overall, the findings demonstrate that the effectiveness of attention-based imputation models depends strongly on the interaction between temporal feature extraction and attention mechanisms, providing practical guidance for selecting efficient architectures in resource-constrained environmental IoT deployments.
\end{abstract}



\maketitle

\section{Introduction}

The rapid proliferation of Internet of Things (IoT) technologies has enabled large-scale, continuous monitoring of environmental systems through distributed sensor networks. These systems play a critical role in applications such as smart city infrastructure, water resource management, and air quality assessment. By providing high-resolution, real-time data, IoT sensor networks support data-driven decision-making processes essential for improving urban resilience and ensuring environmental sustainability. However, these monitoring systems are inherently prone to data incompleteness caused by sensor malfunctions, communication failures, energy constraints, and harsh operating conditions \citep{R57whaid2022iot_smartcities}. While such missingness is often discussed in the context of downstream analytics, it fundamentally undermines the trustworthiness and operational reliability of the sensing platform itself. Achieving reliable data recovery is therefore not merely a post-processing step, but a requirement for ensuring the integrity of the entire sensing chain \citep{R58karkouch2016dataquality_iot}.

Traditional imputation approaches, such as mean substitution and statistical interpolation, often fail to capture the complex, nonlinear temporal dependencies inherent in dynamic environmental sensor data. While machine learning techniques have offered improvements, they struggle to model long-term correlations in high-dimensional datasets. Recently, Deep Learning (DL) architectures, specifically Recurrent Neural Networks (RNNs) like Long Short-Term Memory (LSTM) and Gated Recurrent Unit (GRU), have become the standard for modeling sequential dependencies \citep{R58karkouch2016dataquality_iot}. In parallel, Convolutional Neural Networks (CNNs) have been explored for their ability to extract local temporal patterns with high computational efficiency \citep{R60_KHAN2022_info_sci}. Furthermore, multi-head attention mechanisms have gained prominence for their ability to dynamically focus on relevant sequence parts, regardless of temporal distance \citep{R31}.

Despite the success of attention-based hybrid models \citep{MAKE_self, R31, R33}, the relative contribution of the underlying temporal encoder versus the attention mechanism remains insufficiently explored. From a sensor-science perspective, it remains unclear which architectural components are essential for maintaining stable sensing performance across varied failure modes. Existing studies often propose new architectures without isolating individual components, making it difficult to determine whether recurrent memory structures are strictly necessary when powerful attention mechanisms are present. Identifying the optimal encoder processing is critical for developing robust sensing systems that can maintain high reliability even under extreme data loss scenarios.

This study addresses this gap by providing a systematic and controlled comparison of LSTM-, GRU-, and CNN-based encoders within a unified attention framework. By maintaining a consistent multi-head attention mechanism and overall imputation pipeline, the study enables a controlled comparison of recurrent and convolutional temporal-processing architectures, while accounting for differences in computational complexity. The proposed architectures are evaluated on multivariate IoT data with missingness rates ranging from 10\% to 90\% to simulate realistic sensor failure scenarios. Performance is assessed using accuracy metrics, including Root Mean Square Error (RMSE), Mean Absolute Error (MAE), and the coefficient of determination ($R^2$), alongside complexity indicators such as parameter count and Floating-Point Operations (FLOPs). By benchmarking these encoders across four diverse real-world environmental datasets, this work provides a blueprint for selecting architectures that maximize the reliability and trustworthiness of autonomous sensing deployments in the field.



The main contributions of this study are summarized as follows:

\begin{enumerate}
    \item \textbf{Controlled evaluation of temporal-processing architectures for sensor data imputation.}
    A unified multi-head attention framework is employed to systematically compare LSTM-, GRU-, and CNN-based temporal-processing architectures for multivariate environmental time-series imputation. The controlled experimental setting enables an assessment of architecture-dependent imputation performance and islotes the effect of temporal encoder used. 

    \item \textbf{Assessment of recurrent memory versus attention.}
    The study investigates whether explicit recurrent memory is necessary when a multi-head attention mechanism is employed. In particular, the CNN-based variant enables an examination of whether convolutional temporal representations, combined with attention, can provide effective imputation without recurrent state-based temporal modelling.

    \item \textbf{Investigation of convolutional depth and temporal receptive fields.}
    The CNN-based architecture is further investigated through a systematic grid search over the number of convolutional layers and kernel sizes. Nine CNN configurations, obtained by varying the number of layers from $1$ to $3$ and the kernel size from $3$ to $7$, are evaluated to examine how receptive-field coverage influences imputation accuracy and computational complexity. The analysis identifies conditions under which shallow convolutional architectures provide competitive alternatives to recurrent models. 

    \item \textbf{Joint evaluation of imputation accuracy and computational complexity.}
    The investigated architectures are evaluated not only in terms of imputation accuracy, using RMSE, MAE, and $R^2$, but also in terms of computational complexity, including parameter count and Floating-Point Operations (FLOPs). This enables a comparative assessment of the computational trade-offs associated with recurrent and convolutional temporal encoders.

    \item \textbf{Robustness under varying degrees of data loss.}
    The models are systematically evaluated under missing-data ratios ranging from 10\% to 90\%, enabling an assessment of their robustness as the severity of sensor data loss increases.

    \item \textbf{Validation across heterogeneous environmental sensing scenarios and architecture-selection guidance.}
    Experiments on four real-world environmental datasets, covering soil, meteorological, and air-quality monitoring, reveal dataset-dependent differences between recurrent and convolutional approaches. The resulting findings provide evidence-based guidance for selecting attention-based imputation architectures according to accuracy requirements, temporal characteristics, and computational constraints.
\end{enumerate}

Overall, the study moves beyond evaluating a single hybrid architecture by explicitly examining both the temporal encoder type and, for the CNN variant, its architectural configuration. The resulting analysis provides practical insights into the relationship between temporal representation, receptive-field coverage, imputation accuracy, and computational efficiency in attention-based IoT time-series imputation.

The remainder of this paper is organized as follows. Section 2 reviews related work on time-series imputation and attention-based models. Section 3 describes the proposed Sandwiched framework architecture and Section 4 explains the methodology, datasets, and experimental setup. Section 5 presents the experimental results, followed by discussion, practical recommendations, limitations, and future research directions in Section 6. Finally, Section 7 concludes the paper.


\section{Related Work}

Missing data is a common and persistent issue in IoT-based monitoring systems, particularly in environmental and urban sensing applications. Sensor networks deployed in domains such as water systems, air quality monitoring, and smart cities often operate under resource constraints and harsh environmental conditions, making them susceptible to failures and data transmission interruptions. As a result, multivariate time-series datasets collected from such systems frequently contain incomplete observations. Studies have highlighted that missing data can arise from sensor faults, calibration errors, communication loss, and energy-saving strategies in wireless sensor networks \citep{R38, R39}.

The presence of missing values can significantly degrade the performance of downstream analytical tasks, including forecasting, anomaly detection, and decision support systems \citep{R40}. In critical applications such as flood monitoring or pollution tracking, inaccurate or incomplete data may lead to suboptimal or even harmful decisions. Consequently, the development of robust and accurate imputation techniques has become an essential research focus in IoT data analytics.

Early approaches to handling missing data rely on statistical and deterministic methods, such as mean imputation, linear interpolation, spline interpolation, and regression-based techniques \citep{R41}. These methods are computationally efficient and easy to implement; however, they often fail to capture the complex temporal dynamics and nonlinear relationships present in real-world IoT time-series data.

More advanced statistical approaches, including expectation-maximization and Kalman filtering, have been proposed to improve imputation accuracy by modeling temporal dependencies \citep{R42, R43}. While these approaches offer better performance than simple interpolation techniques, they typically assume linearity or predefined probabilistic distributions, which limits their effectiveness in highly dynamic and nonlinear environments.

To overcome the limitations of traditional methods, machine learning techniques have been increasingly applied to time-series imputation. Algorithms such as k-nearest neighbors (KNN), support vector regression (SVR), and ensemble methods like random forests and gradient boosting have demonstrated improved performance by leveraging patterns in the data \citep{R44, R45}.

Despite their advantages, these methods often treat time-series data as independent observations or rely on handcrafted features, limiting their ability to fully exploit temporal dependencies. Furthermore, their performance may degrade when handling high-dimensional multivariate data or large proportions of missing values, which are common in IoT scenarios.

Deep learning models have emerged as powerful tools for modeling sequential data due to their ability to automatically learn complex temporal and nonlinear relationships. Recurrent neural networks (RNNs), particularly Long Short-Term Memory (LSTM) and Gated Recurrent Unit (GRU) architectures, have been widely adopted for time-series imputation tasks \citep{LSTM, R46, R47}. These models are designed to capture long-term dependencies and temporal correlations, making them well-suited for sequential data with missing values \citep{R61_SHI2021_info_sci}.

Notably, models such as Bidirectional Recurrent Imputation for Time Series (BRITS) explicitly incorporate missing value handling within the learning process and have demonstrated strong performance on real-world datasets \citep{R37}. Similarly, GRU-D introduces decay mechanisms to model the influence of missingness over time, further improving imputation accuracy \citep{R48}.

In addition to recurrent models, convolutional neural networks (CNNs) have been explored for time-series analysis and imputation \citep{R60_KHAN2022_info_sci}. CNN-based approaches are effective in extracting local temporal patterns and offer advantages in terms of computational efficiency and parallelization \citep{R49, R50}. However, their ability to capture long-range temporal dependencies is generally more limited compared to recurrent architectures.

Attention mechanisms have recently gained significant attention in sequence modeling tasks due to their ability to dynamically focus on the most relevant parts of the input sequence. The introduction of the Transformer architecture demonstrated that attention mechanisms alone can effectively model long-range dependencies without relying on recurrent structures \citep{R26}.

In the context of time-series imputation, attention mechanisms enable models to selectively weight observed values when reconstructing missing data, thereby improving performance \citep{R51}. Hybrid architectures that combine recurrent neural networks with attention mechanisms have shown promising results in various time-series applications, including forecasting and imputation \citep{R52, R53, R59_CHEN2022_info_sci}. Multi-head attention, in particular, enhances the model's ability to capture diverse temporal relationships by attending to multiple representation subspaces simultaneously \citep{R26}.

More recent studies have explored Transformer-based and attention-only architectures for time-series modeling, demonstrating competitive or superior performance compared to traditional RNN-based approaches \citep{R54, R55}. These findings suggest that attention mechanisms may reduce or even eliminate the need for recurrent memory in certain scenarios.
Although attention-based hybrid models have demonstrated strong performance in time-series imputation, the relative contribution of the temporal encoder and the attention mechanism remains insufficiently understood. Existing studies typically introduce novel architectures that combine recurrent layers with attention mechanisms; however, they rarely isolate and systematically evaluate the impact of each component under controlled experimental conditions.

In particular, it remains unclear whether the performance gains observed in such models are primarily driven by the recurrent encoder (e.g., LSTM or GRU), the attention mechanism, or the interaction between the two. Furthermore, limited attention has been given to comparing recurrent architectures with non-recurrent alternatives, such as CNNs, within the same attention-based framework.

To address these limitations, a systematic and controlled comparison of different temporal encoders integrated with a unified attention mechanism is required. Such an analysis is essential for understanding the trade-offs between model complexity, computational efficiency, and imputation accuracy, and for determining whether attention mechanisms can compensate for the absence of recurrent memory in time-series imputation tasks and how convolutional parameters cotribute to the imputation accuracy.


\section{Proposed Framework Overview}
\label{sec:framework}

The general architecture adopted in this study is motivated by our prior
work~\citep{IDEAL_self, MAKE_self}, which introduced and validated a sandwiched
LSTM--Attention--LSTM design for multivariate IoT time-series imputation. In that
configuration, a first LSTM encoder extracts sequential representations from the
input window; a multi-head attention (MHA) module performs global temporal context
aggregation; and a second LSTM encoder processes the attention-enriched
representations before a linear output layer yields the scalar imputation
estimate. The effectiveness of this sandwiched design demonstrated that coupling
explicit recurrent memory with attention-based aggregation delivers complementary
benefits: the first encoder structures the raw input into sequential feature
representations, the attention module selectively emphasises the most informative
temporal positions regardless of their distance within the window, and the second
encoder integrates these globally-informed features back into a refined sequential
context before prediction. \citet{MAKE_self} investigated the contributions of the pre-attention LSTM, post-attention LSTM, and attention mechanism through component-level ablation experiments, establishing the effectiveness of the complete configuration for multivariate environmental time-series imputation and hence are not repeated here.

The present study addresses a distinct research question by systematically examining the selection of temporal processing architectures within the attention-based framework. Specifically, recurrent architectures based on LSTM and GRU are compared with convolutional configurations of varying depth and kernel size under consistent experimental conditions. The evaluation focuses on imputation accuracy, robustness to increasing missingness, and computational complexity. Three model variants are therefore constructed by replacing both LSTM layers in the sandwich, while keeping the MHA module and all remaining configurations strictly identical, with the following temporal encoders:
(i)~\textbf{LSTM--MHA--LSTM} ~\citep{IDEAL_self, MAKE_self}; (ii)~\textbf{GRU--MHA--GRU}; and (iii)~\textbf{CNN--MHA--CNN}.

\begin{figure}
	\centering
	\includegraphics[scale=0.6]{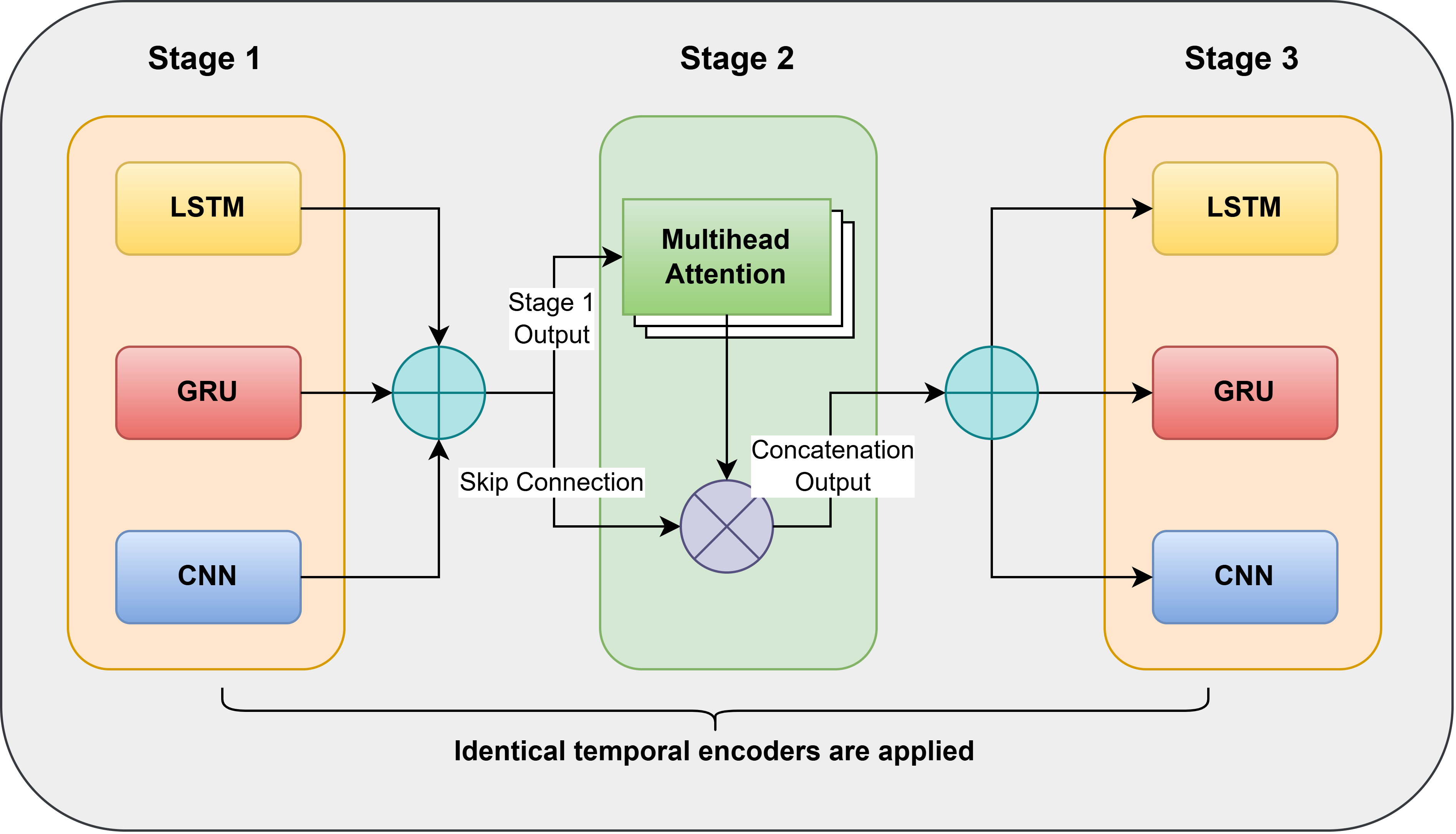}
	\caption{Unified three-stage sandwich architecture.}
  \label{fig:framework}
\end{figure}

As illustrated in Figure~\ref{fig:framework}, each variant follows the same three-stage pipeline applied to the preprocessed windowed input.
\begin{enumerate}
    \item \textbf{Stage 1 — First Temporal Encoder:} A temporal encoder processes
          the input window $\mathbf{X}^{\text{in}} \in \mathbb{R}^{w \times F}$
          and produces a full output sequence of hidden representations
          $\mathbf{H}^{(1)} \in \mathbb{R}^{w \times d}$, where $d$ is the
          encoder hidden dimension. A dropout layer is applied after Stage 1 to
          regularise the representations.

    \item \textbf{Stage 2 — Multi-Head Attention with Skip-Connection
          Concatenation:} The MHA module performs self-attention over
          $\mathbf{H}^{(1)}$, yielding an attention-weighted output
          $\mathbf{A} \in \mathbb{R}^{w \times d}$. The attention output is
          concatenated channel-wise with the Stage 1 encoder output to form
          the augmented representation
          $\mathbf{C} = [\mathbf{H}^{(1)} \,\|\, \mathbf{A}]
          \in \mathbb{R}^{w \times 2d}$, preserving simultaneous access to
          both the locally-structured sequential encoding and the
          globally-aggregated context.

    \item \textbf{Stage 3 — Second Temporal Encoder and Output:} A second
          temporal encoder of the same type processes $\mathbf{C}$ and
          collapses it into a fixed-length context vector
          $\mathbf{h}^{(2)} \in \mathbb{R}^{d}$. After dropout, a single
          fully connected layer maps $\mathbf{h}^{(2)}$ to the scalar
          imputation estimate $\hat{x}$.
\end{enumerate}

The three variants differ \emph{exclusively} in the encoder type used in Stages
1 and 3, ensuring that all observed performance differences are attributable to
the encoder architecture rather than to any other component.

\subsection{Stage 1 and Stage 3: Temporal Encoder Architectures}
\label{sec:encoders}

The same encoder type is used in both Stage 1 and Stage 3. In Stage 1 the encoder
operates with sequence output (\texttt{return\_sequences=True}), producing
$\mathbf{H}^{(1)} \in \mathbb{R}^{w \times d}$. In Stage 3 the encoder collapses
the sequence to a single vector: for recurrent variants this is the final hidden
state (\texttt{return\_sequences=False}); for the CNN variant this is achieved
via global average pooling across the time dimension. A ReLU activation function
is applied as the cell activation in all variants, consistent with prior hybrid
architectures for sensor-data modelling~\citep{R22, R23}.

\subsubsection{LSTM Encoder}

The Long Short-Term Memory (LSTM) network~\citep{LSTM} addresses the vanishing
gradient problem through a gated cell-state mechanism that enables selective
retention and forgetting of information across arbitrary time lags. At each time
step $t$, given input $\mathbf{x}_t$ (from $\mathbf{X}^{\text{in}}$ in Stage 1
or $\mathbf{C}$ in Stage 3), the hidden state $\mathbf{h}_t$ and cell state
$\mathbf{c}_t$ are updated as:
\begin{align}
    \mathbf{i}_t &= \sigma\!\left(\mathbf{W}_i\,\mathbf{x}_t +
                   \mathbf{U}_i\,\mathbf{h}_{t-1} + \mathbf{b}_i\right)
    \label{eq:lstm_i}\\[2pt]
    \mathbf{f}_t &= \sigma\!\left(\mathbf{W}_f\,\mathbf{x}_t +
                   \mathbf{U}_f\,\mathbf{h}_{t-1} + \mathbf{b}_f\right)
    \label{eq:lstm_f}\\[2pt]
    \mathbf{o}_t &= \sigma\!\left(\mathbf{W}_o\,\mathbf{x}_t +
                   \mathbf{U}_o\,\mathbf{h}_{t-1} + \mathbf{b}_o\right)
    \label{eq:lstm_o}\\[2pt]
    \tilde{\mathbf{c}}_t &= \text{ReLU}\!\left(\mathbf{W}_c\,\mathbf{x}_t +
                   \mathbf{U}_c\,\mathbf{h}_{t-1} + \mathbf{b}_c\right)
    \label{eq:lstm_ctilde}\\[2pt]
    \mathbf{c}_t &= \mathbf{f}_t \odot \mathbf{c}_{t-1}
                 + \mathbf{i}_t \odot \tilde{\mathbf{c}}_t
    \label{eq:lstm_c}\\[2pt]
    \mathbf{h}_t &= \mathbf{o}_t \odot \text{ReLU}\!\left(\mathbf{c}_t\right)
    \label{eq:lstm_h}
\end{align}

where $\mathbf{i}_t$, $\mathbf{f}_t$, $\mathbf{o}_t$ are the input, forget, and
output gates; $\sigma(\cdot)$ is the sigmoid activation; and $\odot$ denotes
element-wise multiplication. The LSTM encoder is the direct architectural
baseline, reproducing both stages of the sandwiched design from~\citet{IDEAL_self,
MAKE_self}.

\subsubsection{GRU Encoder}

The Gated Recurrent Unit (GRU)~\cite{R46} consolidates the LSTM gating mechanism
into a reset gate $\mathbf{r}_t$ and an update gate $\mathbf{z}_t$, eliminating
the separate cell state. This reduces the parameter count by approximately 25\%
relative to an equivalently-sized LSTM while retaining the capacity to model
temporal dependencies:
\begin{align}
    \mathbf{r}_t &= \sigma\!\left(\mathbf{W}_r\,\mathbf{x}_t +
                   \mathbf{U}_r\,\mathbf{h}_{t-1} + \mathbf{b}_r\right)
    \label{eq:gru_r}\\[2pt]
    \mathbf{z}_t &= \sigma\!\left(\mathbf{W}_z\,\mathbf{x}_t +
                   \mathbf{U}_z\,\mathbf{h}_{t-1} + \mathbf{b}_z\right)
    \label{eq:gru_z}\\[2pt]
    \tilde{\mathbf{h}}_t &= \text{ReLU}\!\left(\mathbf{W}_h\,\mathbf{x}_t +
                   \mathbf{U}_h\,(\mathbf{r}_t \odot \mathbf{h}_{t-1})
                   + \mathbf{b}_h\right)
    \label{eq:gru_htilde}\\[2pt]
    \mathbf{h}_t &= (1 - \mathbf{z}_t) \odot \mathbf{h}_{t-1}
                 + \mathbf{z}_t \odot \tilde{\mathbf{h}}_t
    \label{eq:gru_h}
\end{align}

The reset gate modulates how much of $\mathbf{h}_{t-1}$ informs the candidate
activation $\tilde{\mathbf{h}}_t$, while the update gate interpolates between the
candidate and the previous state. Evaluating GRU within the same sandwich
framework tests whether this architectural simplification over LSTM translates to
any loss of imputation fidelity under the support of the shared MHA module.

\subsubsection{CNN Encoder}
\label{sec:cnn_encoder}

As a non-recurrent alternative, a stack of one-dimensional causal convolutional
layers is adopted to investigate whether explicit sequential memory is necessary
when the architecture is equipped with a global attention mechanism. Unlike
recurrent networks, convolutional layers process the entire input sequence in
parallel, offering substantially lower inference latency and more favourable
computational scaling. Each stage in the CNN variant comprises $L$ causal
convolutional layers with kernel size $k$, each followed by batch normalisation
and a ReLU activation:
\begin{equation}
    \mathbf{z}^{(l)}_t = \text{ReLU}\!\left(
    \text{BN}\!\left(
        \sum_{j=0}^{k-1} \mathbf{W}^{(l)}_j\,\mathbf{z}^{(l-1)}_{t-j}
        + \mathbf{b}^{(l)}
    \right)\right), \quad l = 1, \ldots, L
    \label{eq:cnn}
\end{equation}
where $\mathbf{z}^{(0)}_t = \mathbf{x}_t$ is the step-$t$ encoder input,
$\mathbf{W}^{(l)}_j \in \mathbb{R}^{d \times d}$ are the convolutional filter
weights at layer $l$ and kernel offset $j$, and $\text{BN}(\cdot)$ denotes
batch normalisation. Causal (left) padding of length $k{-}1$ ensures that the
representation at step $t$ is conditioned solely on inputs at steps
$\{t{-}k{+}1, \ldots, t\}$, preserving temporal causality. In Stage 1, the
output feature maps form the sequence
$\mathbf{H}^{(1)} = [\mathbf{z}^{(L)}_1, \ldots, \mathbf{z}^{(L)}_w]$. In
Stage 3, global average pooling collapses the output sequence to the fixed-length
vector $\mathbf{h}^{(2)} = \frac{1}{w}\sum_{t=1}^{w}\mathbf{z}^{(L)}_t$.

A critical distinction between CNN and recurrent encoders is that the temporal
coverage of a convolutional stack is bounded by its \emph{receptive field},
whereas LSTM and GRU can in principle propagate gradients across the entire
sequence through their gating mechanisms. The receptive field $\mathcal{R}$ of an
$L$-layer causal CNN with kernel size $k$ is:
\begin{equation}
    \mathcal{R}(L, k) = L\,(k - 1) + 1
    \label{eq:rf}
\end{equation}
This bounded coverage is the key structural difference between CNN and recurrent
encoders in the context of temporal imputation, and motivates a dedicated
architectural configuration study.


\paragraph{\textbf{CNN Architectural Configuration Study}}
\label{sec:cnn_config}

While both LSTM and GRU capture temporal dependencies through gating mechanisms
that propagate information across the entire window length, a CNN encoder's
temporal coverage is strictly limited by its receptive field $\mathcal{R}(L, k)$
(Equation~\ref{eq:rf}). A single-layer CNN with a narrow kernel therefore spans
only a small portion of the input window, which may be insufficient to provide
the Stage 2 attention module with informative sequential representations.
Conversely, increasing $L$ or $k$ expands the receptive field at the cost of
additional parameters and FLOPs.

To determine whether a CNN encoder can effectively substitute for recurrent memory
within the attention framework, and to to investigate how receptive-field coverage affects imputation performance and computational complexity, a full grid search is
conducted over:

\begin{itemize}
    \item \textbf{Number of convolutional layers per stage:}
          $L \in \{1, 2, 3\}$
    \item \textbf{Kernel size:} $k \in \{3, 5, 7\}$
\end{itemize}

The same values of $L$ and $k$ are applied symmetrically in both Stage 1 and
Stage 3. This yields nine distinct CNN--MHA--CNN configurations, summarised in
Table~\ref{tab:cnn_grid} together with their receptive fields per stage.
\begin{table}[width=.7\linewidth,cols=4,pos=h]
\caption{CNN architectural configuration grid. The receptive field $\mathcal{R}(L,k)=L(k-1)+1$ is computed per CNN stage.}
\label{tab:cnn_grid}
\begin{tabular*}{\tblwidth}{@{}LCCC@{}}
\toprule
\textbf{Configuration} & \textbf{Layers} ($L$) &
\textbf{Kernel} ($k$) &
\textbf{Receptive field per stage} ($\mathcal{R}$) \\
\midrule
CNN-L1k3 & 1 & 3 & 3 \\
CNN-L1k5 & 1 & 5 & 5 \\
CNN-L1k7 & 1 & 7 & 7 \\
CNN-L2k3 & 2 & 3 & 5 \\
CNN-L2k5 & 2 & 5 & 9 \\
CNN-L2k7 & 2 & 7 & 13 \\
CNN-L3k3 & 3 & 3 & 7 \\
CNN-L3k5 & 3 & 5 & 13 \\
CNN-L3k7 & 3 & 7 & 19 \\
\bottomrule
\end{tabular*}
\end{table}
This grid serves two purposes. First, it ensures that the CNN variant is given a
fair opportunity to match the temporal coverage of the recurrent encoders by
exploring configurations with progressively larger receptive fields. Second, it
reveals whether imputation accuracy is primarily driven by raw receptive field
size or by the structural nature of the encoder (i.e., convolutional versus
recurrent), providing empirical evidence on the ability of the attention mechanism
to compensate for the absence of recurrent memory when temporal coverage is held
constant.

All nine CNN configurations are trained and evaluated under the same conditions as
the LSTM and GRU variants 
. For the final cross-encoder
comparison, the best-performing CNN configuration, selected on the basis of
validation RMSE, is used as the representative CNN--MHA--CNN result against
LSTM--MHA--LSTM and GRU--MHA--GRU.


\subsection{Stage 2: Multi-Head Attention with Skip-Connection Concatenation}
\label{sec:attention}

Following Stage 1, a multi-head attention (MHA) module~\cite{R26} is applied to
the encoder output sequence $\mathbf{H}^{(1)} \in \mathbb{R}^{w \times d}$
in self-attention mode. MHA enables the model to selectively aggregate temporal
context from all positions in the window simultaneously, weighting observations
that are most informative for reconstructing the missing target value regardless
of their position within the window.

For each of the $N_h$ attention heads, independent query, key, and value matrices
are obtained from $\mathbf{H}^{(1)}$ via learned linear projections:
\begin{equation}
    \mathbf{Q}_h = \mathbf{H}^{(1)}\mathbf{W}^{Q}_h, \quad
    \mathbf{K}_h = \mathbf{H}^{(1)}\mathbf{W}^{K}_h, \quad
    \mathbf{V}_h = \mathbf{H}^{(1)}\mathbf{W}^{V}_h,
    \quad h = 1, \ldots, N_h
    \label{eq:qkv}
\end{equation}
where $\mathbf{W}^{Q}_h, \mathbf{W}^{K}_h \in \mathbb{R}^{d \times d_k}$ and
$\mathbf{W}^{V}_h \in \mathbb{R}^{d \times d_v}$, with $d_k = d_v = d / N_h$.
The scaled dot-product attention for each head is computed as:
\begin{equation}
    \text{head}_h =
    \text{softmax}\!\left(\frac{\mathbf{Q}_h\mathbf{K}_h^{\top}}{\sqrt{d_k}}\right)
    \mathbf{V}_h \;\in\; \mathbb{R}^{w \times d_v}
    \label{eq:sdpa}
\end{equation}
The scaling by $1/\sqrt{d_k}$ prevents dot-product magnitudes from pushing the
softmax function into saturation regions of near-zero gradient~\cite{R26}.
The head outputs are concatenated and projected:
\begin{equation}
    \mathbf{A} = \bigl[
    \text{head}_1 \;\|\; \cdots \;\|\; \text{head}_{N_h}
    \bigr]\,\mathbf{W}^{O} \;\in\; \mathbb{R}^{w \times d}
    \label{eq:mha_out}
\end{equation}
The attention output $\mathbf{A}$ is then combined with the Stage 1 encoder
output through a channel-wise skip-connection concatenation:
\begin{equation}
    \mathbf{C} = \bigl[\mathbf{H}^{(1)} \;\|\; \mathbf{A}\bigr]
    \;\in\; \mathbb{R}^{w \times 2d}
    \label{eq:concat}
\end{equation}
This concatenation, rather than summation, preserves both the original sequential
encoding and the globally-aggregated context as separate and complementary
feature streams. The doubled input dimensionality $2d$ provides the Stage 3
encoder with richer representations without increasing the number of attention
parameters. For the CNN variant, this concatenated input is particularly important,
as the global context in $\mathbf{A}$ supplements the bounded local patterns
captured by the convolutional stage, potentially compensating for the limited
receptive field of narrow or shallow CNN configurations.


\subsection{Output Layer}
\label{sec:output}

The Stage 3 encoder produces a fixed-length context vector
$\mathbf{h}^{(2)} \in \mathbb{R}^{d}$. After dropout, a single fully connected
linear layer maps this vector to the scalar imputation estimate:
\begin{equation}
    \hat{x} = \mathbf{h}^{(2)}\,\mathbf{W}^{\text{out}} + b^{\text{out}}
    \label{eq:output}
\end{equation}
where $\mathbf{W}^{\text{out}} \in \mathbb{R}^{d \times 1}$ and
$b^{\text{out}} \in \mathbb{R}$.


\section{Materials and Methods}

\subsection{Problem Formulation}
\label{sec:problem}

Let $\mathbf{X} \in \mathbb{R}^{T \times F}$ denote a multivariate time-series
matrix collected from an IoT sensor network over $T$ time steps and $F$ sensor
channels. In practice, a fraction of entries in $\mathbf{X}$ is missing due to
sensor malfunctions, communication dropouts, or energy-saving protocols. For each
missing entry at position $(t, f)$, the imputation objective is to estimate the
true value $x_{t,f}$ using the available temporal context drawn from a surrounding
window of multivariate observations.

Formally, given a sliding window of width $w$ ending at time step $t$, the model
takes the windowed sub-matrix $\mathbf{X}_{(t-w+1):t} \in \mathbb{R}^{w \times F}$
as input and produces a scalar prediction $\hat{x}_{t,f}$ for the target sensor
channel $f$. The model is trained on complete windows with known ground-truth
labels, and performance is evaluated by artificially introducing missing values
into otherwise complete held-out data at controllable missingness rates
$\rho \in \{10\%, 20\%, \ldots, 90\%\}$, imputing the removed positions, and
comparing $\hat{x}_{t,f}$ against the known ground truth.

The learning objective is the standard mean squared error (MSE) computed over all
predicted outputs in a training batch:
\begin{equation}
    \mathcal{L}(\theta) = \frac{1}{N} \sum_{n=1}^{N}
    \bigl(x_{n} - \hat{x}_{n}\bigr)^{2}
    \label{eq:loss}
\end{equation}
where $N$ is the number of training samples in the batch and $\theta$ denotes all learnable parameters.


\subsection{Environmental Monitoring Datasets}

To evaluate the influence of different temporal encoders within a unified attention-based framework, experiments were conducted using four real-world environmental monitoring datasets representing diverse sensing modalities and temporal characteristics. The selected datasets cover soil monitoring, meteorological monitoring, and air quality sensing applications, thereby providing a comprehensive evaluation environment for assessing the robustness and generalizability of the investigated architectures.

The datasets were chosen because they exhibit varying levels of temporal complexity, inter-variable dependency, and dynamic behaviour commonly encountered in IoT-based environmental monitoring systems. Such diversity is essential for determining whether the effectiveness of a temporal encoder is consistent across different sensing scenarios or dependent upon the characteristics of the monitored phenomenon.
\begin{table}[width=\linewidth,cols=6,pos=h]
\caption{Summary of environmental monitoring datasets used in this study.}
\label{tab:datasets}
\begin{tabular*}{\tblwidth}{@{}LLLLLC@{}}
\toprule
\textbf{Dataset} &
\textbf{Domain} &
\textbf{Target Variable} &
\textbf{Sampling} &
\textbf{Monitoring Period} &
\textbf{Variables} \\
\midrule
SoilTemp &
Soil Monitoring &
\texttt{temp\_top} &
15 min &
Apr 2021--Sep 2021 &
4 \\
Weather &
Meteorological Monitoring &
\texttt{tempAvg} &
1 h &
Jun 2024--Oct 2025 &
9 \\
AirQuality-O$_3$ &
Air Quality Monitoring &
O$_3$ Sensor1 &
15 min &
Sep 2015--Feb 2016 &
5 \\
AirQuality-NO$_2$/O$_3$ &
Air Quality Monitoring &
NO$_2$/O$_3$ Sensor3 &
15 min &
Sep 2015--Feb 2016 &
5 \\
\bottomrule
\end{tabular*}
\end{table}
\subsubsection{Soil Temperature Dataset}

The SoilTemp dataset is derived from an environmental sensing deployment that continuously monitored soil conditions using multiple in-situ temperature sensors. Measurements were recorded at a temporal resolution of 15 minutes over a monitoring period of approximately six months. The dataset originates from the environmental monitoring study presented in \citet{R5}.

The prediction target is the soil temperature measured at 12 cm above ground level (\texttt{temp\_top}). Additional explanatory variables include temperature measurements obtained at the soil surface (\texttt{temp\_mid}), subsurface temperature measurements recorded 10 cm below ground level (\texttt{temp\_bot}), and relative humidity observations. The dataset exhibits strong temporal continuity, making it suitable for evaluating a model's ability to capture long-range temporal dependencies and seasonal patterns.

Compared with the other datasets considered in this study, the SoilTemp dataset exhibits relatively smooth temporal transitions and lower short-term variability. Consequently, it provides a useful benchmark for assessing the effectiveness of recurrent memory mechanisms in modelling gradual environmental processes.

\subsubsection{Meteorological Dataset}

The Weather dataset was collected from an automated weather station deployed as part of the SuDS+ environmental monitoring project in Stanley, Durham, United Kingdom. The dataset contains hourly observations spanning approximately sixteen months and includes a diverse set of atmospheric measurements.

The target variable is average air temperature (\texttt{tempAvg}), while the input variables comprise average humidity, wind direction, wind speed, dew point, wind gust, heat index, wind chill, and rainfall measurements. These variables collectively characterize local weather conditions and exhibit both short-term fluctuations and long-term seasonal trends.

Due to the complex interactions among meteorological variables and the extended observation period, this dataset presents a challenging multivariate prediction problem. It therefore provides an effective platform for evaluating the ability of different temporal encoders to learn long-term environmental dependencies while maintaining computational efficiency.

\subsubsection{Air Quality Datasets}

Air quality monitoring introduces additional challenges for time-series imputation owing to nonlinear interactions among atmospheric variables. To investigate model performance under such circumstances, two air quality datasets derived from a publicly available \citet{R35} environmental monitoring campaign, previously presented by \citet{R32} were included in the evaluation.

The datasets comprise measurements collected from low-cost gas sensors co-located with Federal Equivalent Method (FEM) reference instruments at an urban monitoring station in Denver, Colorado, USA. Observations were aggregated at 15-minute intervals over a monitoring period of approximately six months.

The first dataset focuses on ozone monitoring (Air Quality O$_3$), where the target variable is the measurement obtained from Sensor1. The second dataset focuses on combined nitrogen dioxide and ozone sensing (Air Quality NO$_2$/O$_3$), with Sensor3 selected as the prediction target. For both datasets, auxiliary variables include corresponding reference monitor measurements, temperature observations, relative humidity, and additional gas sensor readings.

Unlike the SoilTemp dataset, air quality observations frequently exhibit abrupt fluctuations driven by meteorological influences and emission patterns. These characteristics create a more demanding imputation environment and provide an opportunity to evaluate whether attention mechanisms can compensate for reduced recurrent memory when modelling highly dynamic environmental processes.

\subsubsection{Dataset Selection Rationale}

Collectively, the selected datasets represent a broad spectrum of environmental sensing applications, ranging from slowly varying soil processes to highly dynamic atmospheric phenomena. The datasets differ in temporal resolution, monitoring duration, variable composition, and temporal complexity, thereby providing a rigorous benchmark for evaluating the proposed architectures.

By assessing all temporal encoder variants on the same collection of environmental datasets, the study establishes a consistent experimental framework for analysing the trade-offs between imputation accuracy and model complexity. This design directly supports the primary objective of determining whether the choice of temporal encoder remains important when a common multi-head attention mechanism is employed.


\subsection{Data Preprocessing and Window Construction}
\label{sec:preprocessing}

All datasets undergo the following preprocessing pipeline prior to model training
and evaluation. Each sensor channel is independently standardised to zero mean
and unit variance using statistics computed exclusively on the training partition;
the same parameters are applied consistently to the validation and test sets to
prevent data leakage. Residual missing values within the training set are filled
using linear interpolation to ensure continuity during window construction; this
low-level fill is applied solely to facilitate the sliding-window procedure and
does not constitute the imputation operation evaluated in this study.

A sliding window of width $w$ is applied to the preprocessed time series with a
step size of one. Each window
$\mathbf{X}^{\text{in}}_t = \mathbf{X}_{(t-w+1):t} \in \mathbb{R}^{w \times F}$
is paired with the ground-truth scalar $x_{t,f}$ of the target channel $f$ at
the final time step of the window.

For the controlled evaluation of imputation accuracy, values in the target channel
are artificially removed from complete test-set windows at missingness rates
$\rho \in \{10\%, 20\%, \ldots, 90\%\}$ using a uniformly random removal strategy,
simulating the random sensor failures typical of environmental IoT
deployments~\citep{R5, R6}. The model reconstructs the removed values; these
predictions are compared against the known ground truth to compute the evaluation
metrics described in Section~\ref{sec:metrics}.


\subsection{Training Configuration}
\label{sec:training}

All model variants; LSTM--MHA--LSTM, GRU--MHA--GRU, and all nine
CNN--MHA--CNN configurations are trained end-to-end by minimising the MSE loss
(Equation~\ref{eq:loss}) using the Adam optimiser~\citep{R22}. The shared hyperparameters applied uniformly to all variants are listed in Table~\ref{tab:hyperparams}. CNN-specific parameters ($L$ and $k$) vary across
configurations as defined in Table~\ref{tab:cnn_grid}; all other settings are held constant. This controlled configuration ensures that performance differences
across variants and CNN configurations are attributable solely to the encoder architecture.
\begin{table}[width=0.6\linewidth,cols=2,pos=h]
\caption{Hyperparameter configuration shared across all model variants.}
\label{tab:hyperparams}
\begin{tabular*}{\tblwidth}{@{}LC@{}}
\toprule
\textbf{Hyperparameter} & \textbf{Value} \\
\midrule
Encoder hidden/filter dimension ($d$) & 64 \\
Number of attention heads ($N_h$) & 6 \\
Attention key dimension ($d_k$) & 64 \\
Cell/output activation (all encoders) & ReLU \\
Input window size ($w$) & 30 \\
Dropout rate ($p_{\text{drop}}$) & 0.3 \\
Optimiser & Adam \\
Initial learning rate & $1\times10^{-3}$ \\
Batch size & 32 \\
Maximum training epochs & 100 \\
Loss function & MSE (Equation~\ref{eq:loss}) \\
\bottomrule
\end{tabular*}
\end{table}
\subsection{Experimental Setup and Reproducibility}
\label{sec:setup}

All experiments were conducted on a personal laptop without GPU acceleration,
using TensorFlow~2.x in a CPU-only configuration
(\texttt{CUDA\_VISIBLE\_DEVICES="-1"}). Restricting execution to CPU eliminates
the run-to-run floating-point variability inherent in GPU parallel reduction
operations, which persists even under a fixed seed due to non-associative
reordering of floating-point summations~\citep{R56GPUvar}.

To ensure a controlled and fair architecture comparison in which any
observed performance difference between variants is attributable solely to the encoder type, a strictly deterministic execution environment was enforced
throughout. Specifically: (i) a single global seed ($s = 42$) was applied consistently to the Python standard library, NumPy, and TensorFlow random number generators; (ii) intra-operation and inter-operation parallelism were
each constrained to a single thread; (iii) deterministic TensorFlow operations
were enabled via \texttt{TF\_DETERMINISTIC\_OPS=1} and
\texttt{tf.config.experimental.enable\_op\_determinism()}; (iv) the graph-level
meta-optimizer was disabled to prevent algebraically equivalent but numerically
distinct kernel substitutions; and (v) the Keras session was explicitly cleared
at the start of each cross-validation fold to prevent weight or state
accumulation between folds.

Within this environment, results are bitwise reproducible on identical hardware.
Cross-platform numerical differences may arise from hardware-level floating-point
implementations; however, since all three encoder variants are evaluated on the
same machine under identical conditions, such differences cannot introduce bias
into the comparative conclusions of this study. Performance metrics are reported
as mean $\pm$ standard deviation over five independent runs, where the
observed variance reflects fold-level data partitioning rather than
initialisation noise. The experimental configuration for the CNN architectural
grid search and the selection of the representative CNN result are described in
Sections~\ref{sec:cnn_config} and~\ref{sec:training}.


\subsection{Evaluation Metrics}
\label{sec:metrics}

Model performance is assessed using accuracy and computational efficiency metrics
to provide a holistic comparison of each encoder's suitability for real-world
sensing deployments.

\textbf{Root Mean Square Error (RMSE)} penalises large reconstruction errors
more heavily and is expressed in the same units as the sensor measurement:
\begin{equation}
    \text{RMSE} = \sqrt{\frac{1}{|\Omega|}
    \sum_{n \in \Omega}\!\bigl(x_n - \hat{x}_n\bigr)^{2}}
    \label{eq:rmse}
\end{equation}
\textbf{Mean Absolute Error (MAE)} provides a scale-interpretable measure of
average absolute deviation that is less sensitive to outliers:
\begin{equation}
    \text{MAE} = \frac{1}{|\Omega|}
    \sum_{n \in \Omega}\!\bigl|x_n - \hat{x}_n\bigr|
    \label{eq:mae}
\end{equation}
\textbf{Coefficient of determination} ($R^{2}$) quantifies the proportion of
signal variance captured by the imputed values, with $R^{2} = 1$ indicating
perfect reconstruction:
\begin{equation}
    R^{2} = 1 -
    \frac{\displaystyle\sum_{n \in \Omega}(x_n - \hat{x}_n)^{2}}
         {\displaystyle\sum_{n \in \Omega}(x_n - \bar{x})^{2}}
    \label{eq:r2}
\end{equation}
where $\Omega$ is the set of held-out test positions and $\bar{x}$ is the
mean ground-truth value over $\Omega$.

These metrics are evaluated at each missingness
rate $\rho$ to characterise how each encoder degrades under progressively more
severe sensor failure scenarios representative of real-world environmental
monitoring deployments.

\textbf{Computational efficiency} is quantified through (i) \emph{trainable
parameter count} $|\theta|$, reflecting model memory footprint and suitability
for embedded sensing platforms, and (ii) \emph{Floating-Point Operations
(FLOPs)}, providing a hardware-agnostic proxy for inference cost. FLOPs were computed based on the static computational graph using TensorFlow profiler. For the CNN variants, both measures are recorded with different $L$ and $k$, to study the trade-off between receptive field coverage and computational overhead to evaluate a central result of the configuration study in Section~\ref{sec:cnn_config}.


\section{Results}
\subsection{Cross-Validation Performance}
\label{sec:cv_performance}
The cross-validation results in Tables \ref{tab:soil_weather} and \ref{tab:no2o3_o3} demonstrate that the models, particularly the recurrent architectures, are trained reliably and exhibit strong generalisation across unseen data. Among all models, \textbf{LSTM consistently achieves the best performance}, characterised by low MAE and RMSE values alongside high $R^2$ scores with relatively small standard deviations. This indicates stable learning behaviour and minimal sensitivity to data partitioning. GRU follows a similar trend but shows slightly higher variability, suggesting marginally reduced robustness compared to LSTM.

In contrast, convolutional models display a clear dependency on architectural complexity. Shallow CNN variants (e.g., CNN-K3 and CNN-K5) maintain moderate accuracy with relatively low variance, indicating acceptable generalisation. However, deeper architectures (CNN2 and CNN3) exhibit substantially higher variability across folds, particularly for the SoilTemp and $\mathrm{NO}_2/\mathrm{O}_3$ datasets. Large standard deviations in RMSE and $R^2$, and in some cases degraded mean performance, reflect instability and increased susceptibility to overfitting. This suggests that increasing CNN depth does not improve model reliability; instead, it introduces sensitivity to data variations and reduces consistency.

\begin{table}[width=0.9\linewidth,cols=7,pos=h]
\caption{Cross-validation performance comparison for SoilTemp and Weather datasets (mean $\pm$ standard deviation).}
\label{tab:soil_weather}
\scriptsize
\begin{tabular*}{\tblwidth}{@{}LCCCCCC@{}}
\toprule
& \multicolumn{3}{c}{\textbf{SoilTemp}} & \multicolumn{3}{c}{\textbf{Weather}} \\
\cmidrule(lr){2-4} \cmidrule(lr){5-7}
\textbf{Model} & \textbf{MAE} & \textbf{RMSE} & $\mathbf{R^2}$ & \textbf{MAE} & \textbf{RMSE} & $\mathbf{R^2}$ \\
\midrule

LSTM & $0.5808 \pm 0.0648$ & $0.8174 \pm 0.0820$ & $0.9431 \pm 0.0113$ & $1.3854 \pm 0.2664$ & $1.8361 \pm 0.3084$ & $0.9635 \pm 0.0137$ \\

GRU & $0.6222 \pm 0.0441$ & $0.8876 \pm 0.0621$ & $0.9331 \pm 0.0093$ & $2.0597 \pm 0.3812$ & $2.6160 \pm 0.4502$ & $0.9259 \pm 0.0258$ \\

CNN-K3 & $0.8746 \pm 0.0370$ & $1.2659 \pm 0.0393$ & $0.8644 \pm 0.0079$ & $1.9957 \pm 0.8991$ & $2.4777 \pm 0.9494$ & $0.9276 \pm 0.0572$ \\

CNN-K5 & $0.7465 \pm 0.0752$ & $1.0105 \pm 0.0897$ & $0.9131 \pm 0.0150$ & $1.9978 \pm 0.7013$ & $2.5147 \pm 0.6448$ & $0.9298 \pm 0.0336$ \\

CNN-K7 & $1.0394 \pm 0.2389$ & $1.1742 \pm 0.1901$ & $0.8812 \pm 0.0371$ & $1.9426 \pm 0.3912$ & $2.4684 \pm 0.4268$ & $0.9341 \pm 0.0230$ \\

CNN2-K3 & $1.3133 \pm 0.2916$ & $2.5316 \pm 1.3324$ & $0.3327 \pm 0.7298$ & $2.3158 \pm 0.3384$ & $3.2825 \pm 0.8098$ & $0.8805 \pm 0.0636$ \\

CNN2-K5 & $1.4403 \pm 0.6261$ & $2.6405 \pm 1.8684$ & $0.1662 \pm 1.2215$ & $2.5402 \pm 0.6421$ & $3.3497 \pm 0.6776$ & $0.8776 \pm 0.0482$ \\

CNN2-K7 & $1.0238 \pm 0.0838$ & $1.5947 \pm 0.2262$ & $0.7816 \pm 0.0556$ & $3.2121 \pm 0.5639$ & $4.2148 \pm 0.3951$ & $0.8110 \pm 0.0341$ \\

CNN3-K3 &
$1.4125 \pm 0.6607$ & $2.5287 \pm 1.6540$ & $0.2801 \pm 0.9964$ & $2.6338 \pm 0.8361$ & $3.8199 \pm 1.0927$ & $0.8357 \pm 0.0945$ \\

CNN3-K5 &
$1.1516 \pm 0.4489$ & $2.1764 \pm 1.0444$ & $0.5275 \pm 0.4434$ & $2.4539 \pm 0.4501$ & $3.3893 \pm 0.6909$ & $0.8743 \pm 0.0552$ \\

CNN3-K7 & $1.1004 \pm 0.4262$ & $2.1085 \pm 1.0339$ & $0.5509 \pm 0.4912$ & $3.1912 \pm 1.2066$ & $4.5432 \pm 1.8699$ & $0.7522 \pm 0.1902$ \\

\bottomrule
\end{tabular*}
\end{table}

The superior performance of LSTM can be attributed to its ability to capture long-term temporal dependencies through gated memory mechanisms, which are well suited to sequential environmental data. In contrast, CNN-based models, while effective at extracting local spatial patterns, are less capable of modelling temporal continuity, particularly when the architecture becomes overly deep and prone to over-parameterisation.

\begin{table}[width=0.9\linewidth,cols=7,pos=h]
\caption{Cross-Validation performance comparison for $\mathrm{NO}_2/\mathrm{O}_3$ and $\mathrm{O}_3$ datasets (mean $\pm$ standard deviation).}
\label{tab:no2o3_o3}
\scriptsize
\begin{tabular*}{\tblwidth}{@{}LCCCCCC@{}}
\toprule
& \multicolumn{3}{c}{$\mathbf{NO}_2/\mathbf{O}_3$} & \multicolumn{3}{c}{$\mathbf{O}_3$} \\
\cmidrule(lr){2-4} \cmidrule(lr){5-7}
\textbf{Model} & \textbf{MAE} & \textbf{RMSE} & $\mathbf{R^2}$ & \textbf{MAE} & \textbf{RMSE} & $\mathbf{R^2}$ \\
\midrule

LSTM & $1.1714 \pm 0.0807$ & $1.6747 \pm 0.0724$ & $0.9656 \pm 0.0029$ & $0.9247 \pm 0.0549$ & $1.4755 \pm 0.0343$ & $0.9734 \pm 0.0013$ \\

GRU  & $1.4079 \pm 0.2884$ & $1.9592 \pm 0.3964$ & $0.9516 \pm 0.0202$ & $0.00138 \pm 0.00026$ & $0.00196 \pm 0.00011$ & $0.9497 \pm 0.0046$ \\

CNN-K3 & $1.5426 \pm 0.3052$ & $2.0906 \pm 0.3991$ & $0.9449 \pm 0.0227$ & $0.00118 \pm 0.00004$ & $0.00194 \pm 0.00009$ & $0.9514 \pm 0.0052$ \\

CNN-K5 & $1.4483 \pm 0.1877$ & $1.9508 \pm 0.1955$ & $0.9531 \pm 0.0092$ & $0.00114 \pm 0.00005$ & $0.00190 \pm 0.00007$ & $0.9528 \pm 0.0028$ \\

CNN-K7 & $1.7134 \pm 0.1916$ & $2.3179 \pm 0.2555$ & $0.9337 \pm 0.0143$ & $0.00114 \pm 0.00005$ & $0.00194 \pm 0.00011$ & $0.9507 \pm 0.0038$ \\

CNN2-K3 & $3.4191 \pm 0.3064$ & $4.3928 \pm 0.3188$ & $0.7629 \pm 0.0350$ & $0.00314 \pm 0.00081$ & $0.00472 \pm 0.00106$ & $0.6978 \pm 0.1384$ \\

CNN2-K5 & $4.2451 \pm 0.5911$ & $6.0104 \pm 1.1349$ & $0.5450 \pm 0.1747$ & $0.00342 \pm 0.00050$ & $0.00508 \pm 0.00110$ & $0.6536 \pm 0.1394$ \\

CNN2-K7 & $4.1304 \pm 0.5669$ & $5.0872 \pm 0.5230$ & $0.6807 \pm 0.0660$ & $0.00342 \pm 0.00048$ & $0.00522 \pm 0.00103$ & $0.6371 \pm 0.1266$ \\

CNN3-K3 & $5.3087 \pm 1.0779$ & $6.8143 \pm 1.2933$ & $0.4161 \pm 0.2128$ & $0.00386 \pm 0.00055$ & $0.00532 \pm 0.00079$ & $0.6243 \pm 0.1075$ \\

CNN3-K5 & $5.4825 \pm 0.4211$ & $7.3863 \pm 0.6845$ & $0.3279 \pm 0.1312$ & $0.00432 \pm 0.00044$ & $0.00584 \pm 0.00091$ & $0.5449 \pm 0.1573$ \\

CNN3-K7 & $5.2344 \pm 0.8590$ & $6.8890 \pm 1.1647$ & $0.4056 \pm 0.2046$ & $0.00398 \pm 0.00089$ & $0.00712 \pm 0.00486$ & $0.1282 \pm 1.2280$ \\

\bottomrule
\end{tabular*}
\end{table}

From a practical perspective, these findings have important implications for real-world deployment. Models intended for operational use, such as environmental monitoring or predictive sensing systems, must provide not only accurate predictions but also consistent performance under varying data conditions. The low variance observed for LSTM and, to a lesser extent, GRU indicates that these models are more reliable for deployment, whereas deeper CNN configurations may lead to unpredictable behaviour and reduced trustworthiness in production environments.


\subsection{Overall Imputation Accuracy}
\label{sec:res_overall}

\begin{figure}
	\centering
	\includegraphics[scale=1.0]{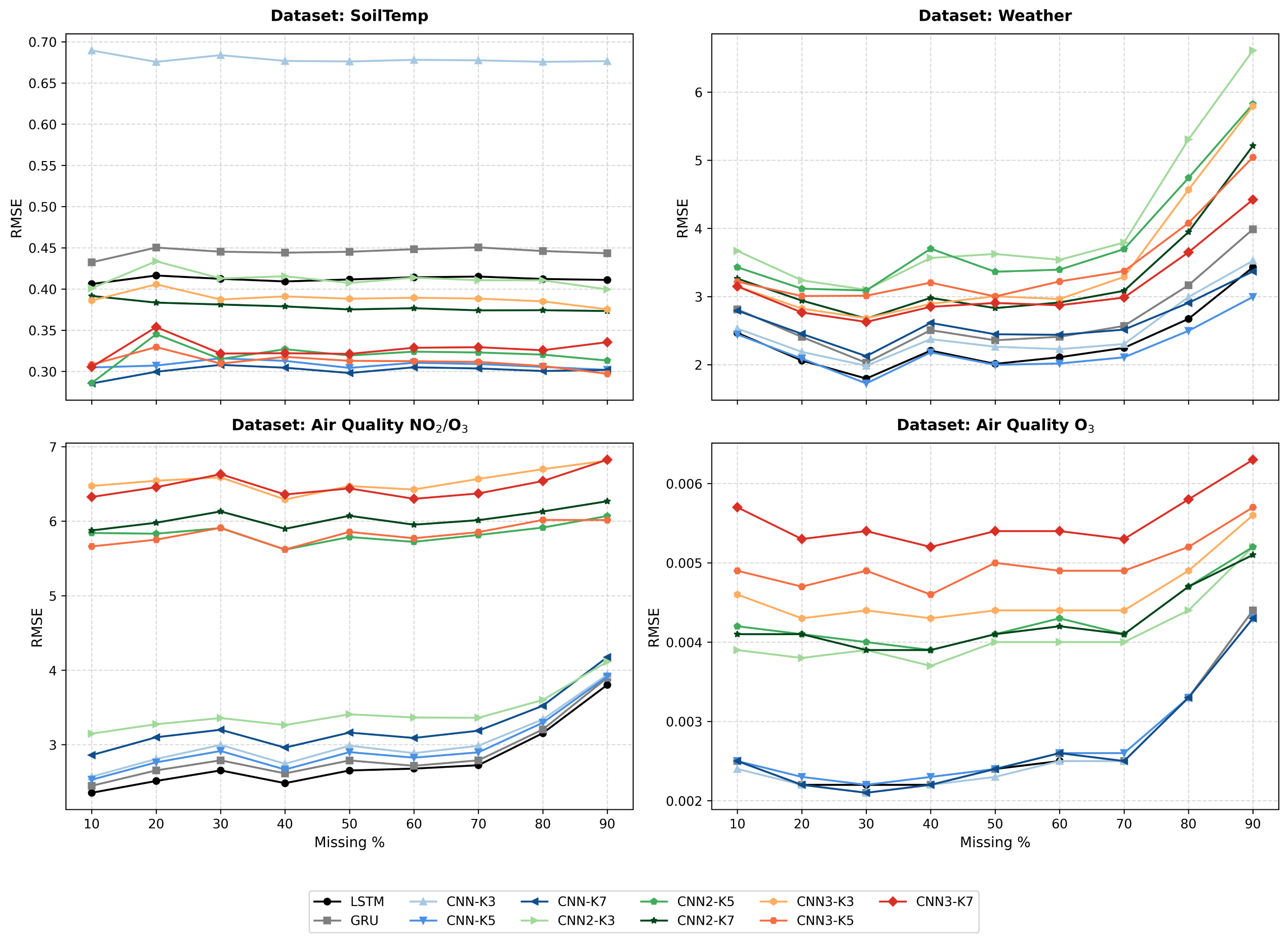}
	\caption{RMSE trend across four datasets.}
  \label{rmse_trend}
\end{figure}

Table~\ref{tab:rmse_performance_summary} reports RMSE at 10\%, 50\%, and 90\% missingness for all eleven configurations across the four datasets, and Table ~\ref{tab:global_performance} shows mean performance metrics over all missing data levels. Figure~\ref{rmse_trend} shows the complete RMSE trend over the full missingness range in a 2$\times$2 panel layout. The corresponding detailed RMSE, MAE and $R^{2}$ results are provided in Appendix (Tables~\ref{tab:rmse_soiltemp} to ~\ref{tab:rmse_o3}, ~\ref{tab:mae_soiltemp} to ~\ref{tab:mae_o3}, and ~\ref{tab:r2_soiltemp} to ~\ref{tab:r2_o3}). For clarity, Figures~\ref{mae_trend} and ~\ref{r2_trend} representing complete MAE and $R^2$ Score trends respectively are also provided in the Appendix.

On the SoilTemp dataset, the CNN encoder with a single convolutional layer and
kernel size $k = 7$ (CNN-K7) achieves the best mean RMSE of 0.3007 and mean
$R^{2}$ of 0.924 across all missingness levels, substantially outperforming both
recurrent baselines. LSTM records a mean RMSE of 0.4120 ($R^{2} = 0.858$), while
GRU achieves a mean RMSE of 0.4451 ($R^{2} = 0.835$). At the representative 50\%
missingness level, the performance margin is equally pronounced. CNN-K7 achieves
RMSE = 0.298 compared to LSTM at 0.412 and GRU at 0.445, corresponding to
improvements of 27.7\% and 33.0\%, respectively. CNN-K5 records comparable
performance (mean RMSE = 0.308, $R^{2}$ = 0.921) and constitutes the second-best
single-layer configuration. By contrast, CNN-K3 is the worst performer across all
configurations on this dataset (mean RMSE = 0.679), demonstrating that a receptive
field of $\mathcal{R} = 3$ is insufficient to capture the temporal structure of
the SoilTemp series. The results indicate that on this dataset, the multi-head
attention mechanism, when supplied with sufficiently rich convolutional features
from a kernel of $k \geq 5$, outperforms explicit recurrent memory at extracting
the dominant temporal patterns.

\begin{table}[width=\linewidth,cols=13,pos=h]
\caption{Comparison of RMSE performance margins under low (10\%), medium (50\%), and extreme (90\%) missing data levels.}
\label{tab:rmse_performance_summary}
\scriptsize
\begin{tabular*}{\tblwidth}{@{}LCCCCCCCCCCCC@{}}
\toprule
\textbf{Model} & \multicolumn{3}{c}{\textbf{SoilTemp}} & \multicolumn{3}{c}{\textbf{Weather}} & \multicolumn{3}{c}{\textbf{NO$_2$/O$_3$}} & \multicolumn{3}{c}{\textbf{O$_3$}} \\
\cmidrule(lr){2-4} \cmidrule(lr){5-7} \cmidrule(lr){8-10} \cmidrule(lr){11-13}
 & \textbf{10\%} & \textbf{50\%} & \textbf{90\%} & \textbf{10\%} & \textbf{50\%} & \textbf{90\%} & \textbf{10\%} & \textbf{50\%} & \textbf{90\%} & \textbf{10\%} & \textbf{50\%} & \textbf{90\%} \\
\midrule
LSTM & 0.4061 & 0.4116 & 0.4110 & 2.4664 & 2.0126 & 3.4296 & \textbf{2.3546} & \textbf{2.6536} & \textbf{3.8031} & 0.0025 & 0.0024 & 0.0044 \\
GRU & 0.4324 & 0.4452 & 0.4434 & 2.8115 & 2.3585 & 3.9882 & 2.4481 & 2.7883 & 3.8977 & 0.0025 & 0.0024 & 0.0044 \\
CNN-K3 & 0.6895 & 0.6761 & 0.6765 & 2.5312 & 2.2638 & 3.5261 & 2.5706 & 2.9865 & 3.9407 & \textbf{0.0024} & \textbf{0.0023} & \textbf{0.0043} \\
CNN-K5 & 0.3048 & 0.3043 & 0.3019 & \textbf{2.4441} & \textbf{1.9981} & \textbf{2.9951} & 2.5301 & 2.8997 & 3.9159 & 0.0025 & 0.0024 & 0.0043 \\
CNN-K7 & \textbf{0.2854} & \textbf{0.2981} & 0.3018 & 2.7932 & 2.4468 & 3.3691 & 2.8604 & 3.1624 & 4.1745 & 0.0025 & 0.0024 & 0.0043 \\
CNN2-K3 & 0.4009 & 0.4074 & 0.3995 & 3.6704 & 3.6249 & 6.6117 & 3.1484 & 3.4080 & 4.1139 & 0.0039 & 0.0040 & 0.0052 \\
CNN2-K5 & 0.2859 & 0.3193 & 0.3132 & 3.4296 & 3.3642 & 5.8249 & 5.8416 & 5.7872 & 6.0691 & 0.0042 & 0.0041 & 0.0052 \\
CNN2-K7 & 0.3916 & 0.3752 & 0.3733 & 3.2634 & 2.8308 & 5.2127 & 5.8756 & 6.0720 & 6.2675 & 0.0041 & 0.0041 & 0.0051 \\
CNN3-K3 & 0.3860 & 0.3882 & 0.3754 & 3.1490 & 3.0053 & 5.7947 & 6.4727 & 6.4711 & 6.8135 & 0.0046 & 0.0044 & 0.0056 \\
CNN3-K5 & 0.3083 & 0.3129 & \textbf{0.2972} & 3.2182 & 3.0016 & 5.0441 & 5.6613 & 5.8554 & 6.0155 & 0.0049 & 0.0050 & 0.0057 \\
CNN3-K7 & 0.3055 & 0.3213 & 0.3355 & 3.1491 & 2.9062 & 4.4233 & 6.3246 & 6.4397 & 6.8244 & 0.0057 & 0.0054 & 0.0063 \\
\bottomrule
\end{tabular*}
\end{table}

On the Weather dataset, CNN-K5 achieves the lowest mean RMSE of 2.229 and highest
mean $R^{2}$ of 0.955 across all missingness levels, narrowly surpassing LSTM
(mean RMSE = 2.334, mean $R^{2}$ = 0.950) and substantially outperforming GRU
(mean RMSE = 2.694, mean $R^{2}$ = 0.933). The advantage of CNN-K5 is most
pronounced at high missingness: at 90\%, CNN-K5 achieves RMSE = 2.995 compared
to LSTM at 3.430, an improvement of 12.7\%. Mean absolute error confirms the same
hierarchy: CNN-K5 achieves mean MAE = 1.551, versus 1.609 for LSTM and 1.973 for
GRU. At 50\% missingness, CNN-K5 and LSTM achieve nearly identical $R^{2}$
values of 0.964 and 0.964, suggesting that on this dataset the two architectural approaches provide equivalent variance explanation under moderate data loss.

\begin{table}[width=\linewidth,cols=13,pos=h]
\caption{Global performance summary of architectural variants averaged across all missing data percentages (10\%--90\%).}
\label{tab:global_performance}
\scriptsize
\begin{tabular*}{\tblwidth}{@{}LCCCCCCCCCCCC@{}}
\toprule
\textbf{Model} & \multicolumn{3}{c}{\textbf{SoilTemp}} & \multicolumn{3}{c}{\textbf{Weather}} & \multicolumn{3}{c}{\textbf{NO$_2$/O$_3$}} & \multicolumn{3}{c}{\textbf{O$_3$}} \\
\cmidrule(lr){2-4} \cmidrule(lr){5-7} \cmidrule(lr){8-10} \cmidrule(lr){11-13}
 & \textbf{MAE} & \textbf{RMSE} & \textbf{R$^2$} & \textbf{MAE} & \textbf{RMSE} & \textbf{R$^2$} & \textbf{MAE} & \textbf{RMSE} & \textbf{R$^2$} & \textbf{MAE} & \textbf{RMSE} & \textbf{R$^2$} \\
\midrule
LSTM & 0.3418 & 0.4120 & 0.8581 & 1.6094 & 2.3338 & 0.9499 & \textbf{2.0418} & \textbf{2.7800} & \textbf{0.8857} & \textbf{0.0016} & 0.0027 & 0.8890 \\
GRU & 0.3668 & 0.4451 & 0.8346 & 1.9731 & 2.6940 & 0.9330 & 2.1065 & 2.8782 & 0.8778 & 0.0016 & 0.0027 & 0.8895 \\
CNN-K3 & 0.5696 & 0.6788 & 0.6143 & 1.7664 & 2.4885 & 0.9432 & 2.2273 & 3.0287 & 0.8653 & 0.0017 & \textbf{0.0026} & \textbf{0.8927} \\
CNN-K5 & 0.2307 & 0.3080 & 0.9206 & \textbf{1.5513} & \textbf{2.2285} & \textbf{0.9550} & 2.1864 & 2.9675 & 0.8705 & 0.0017 & 0.0027 & 0.8892 \\
CNN-K7 & 0.2334 & \textbf{0.3007} & \textbf{0.9244} & 1.9255 & 2.6290 & 0.9378 & 2.3877 & 3.2508 & 0.8452 & 0.0017 & 0.0027 & 0.8903 \\
CNN2-K3 & 0.3171 & 0.4117 & 0.8584 & 3.0129 & 4.0499 & 0.8431 & 2.6201 & 3.4324 & 0.8285 & 0.0030 & 0.0041 & 0.7575 \\
CNN2-K5 & 0.2349 & 0.3192 & 0.9151 & 2.6610 & 3.8176 & 0.8636 & 4.7296 & 5.8339 & 0.5077 & 0.0033 & 0.0043 & 0.7354 \\
CNN2-K7 & 0.3340 & 0.3788 & 0.8798 & 2.4424 & 3.3168 & 0.8971 & 4.7027 & 6.0352 & 0.4730 & 0.0032 & 0.0042 & 0.7419 \\
CNN3-K3 & 0.3022 & 0.3885 & 0.8738 & 2.4969 & 3.4631 & 0.8844 & 4.8965 & 6.5409 & 0.3811 & 0.0035 & 0.0046 & 0.6958 \\
CNN3-K5 & 0.2421 & 0.3118 & 0.9187 & 2.5253 & 3.4624 & 0.8894 & 4.5771 & 5.8282 & 0.5086 & 0.0040 & 0.0050 & 0.6441 \\
CNN3-K7 & \textbf{0.2045} & 0.3271 & 0.9107 & 2.3651 & 3.1367 & 0.9100 & 5.0211 & 6.4714 & 0.3941 & 0.0039 & 0.0055 & 0.5592 \\
\bottomrule
\end{tabular*}
\end{table} 

On the $\mathrm{NO}_2/\mathrm{O}_3$ dataset, LSTM achieves the best performance across all metrics: mean RMSE = 2.780 and mean $R^{2}$ = 0.886. GRU follows with mean RMSE = 2.878 ($R^{2}$ = 0.878). Among single-layer CNN configurations, CNN-K5 is competitive (mean RMSE = 2.968), while CNN-K3 records mean RMSE = 3.029, and CNN-K7 degrades further to 3.251. The most striking result on this dataset is the performance collapse of multi-layer CNN variants: CNN2-K5 achieves a mean RMSE of 5.834 and mean $R^{2}$ of only 0.508, while CNN3-K3 reaches a mean RMSE of 6.541 and
$R^{2}$ = 0.381. At 10\% missingness, the most favourable evaluation
condition, CNN2-K5 records RMSE = 5.842 versus LSTM at 2.355, representing a
148\% increase in error. This performance collapse from $L = 1$ to $L = 2$ with $k \geq 5$ indicates that the attention mechanism cannot recover the temporal signal when the convolutional encoder produces spatially over-aggregated feature representations within the $\mathrm{NO}_2/\mathrm{O}_3$ observations.

On the $\mathrm{O}_3$ dataset, all single-layer configurations (LSTM, GRU, CNN-K3, CNN-K5, and CNN-K7) achieve essentially equivalent performance across the full missingness range. Mean RMSE values cluster tightly between $2.6 \times 10^{-3}$ and
$2.7 \times 10^{-3}$, and mean $R^{2}$ values between 0.889 and 0.893. GRU
achieves $R^{2} = 0.890$ compared to LSTM at $0.889$, with the difference
within the margin of run-to-run fold variability. CNN-K3 records a marginally
superior mean RMSE of $2.55 \times 10^{-3}$ ($R^{2}$ = 0.893). Multi-layer CNN
variants degrade monotonically with depth. CNN2-K3 achieves mean RMSE =
$4.13 \times 10^{-3}$ ($R^{2}$ = 0.758), while CNN3-K7 deteriorates to
$5.46 \times 10^{-3}$ ($R^{2}$ = 0.559). The near-parity of single-layer models
on $\mathrm{O}_3$ suggests that this dataset's temporal dynamics are sufficiently simple to be captured by any encoder architecture with an adequate attention module, and that on such datasets the architectural choice matters primarily for computational efficiency rather than accuracy.

\subsection{Robustness to Missingness Rate}
\label{sec:res_robustness}
 
\begin{figure}
	\centering
	\includegraphics[scale=1.0]{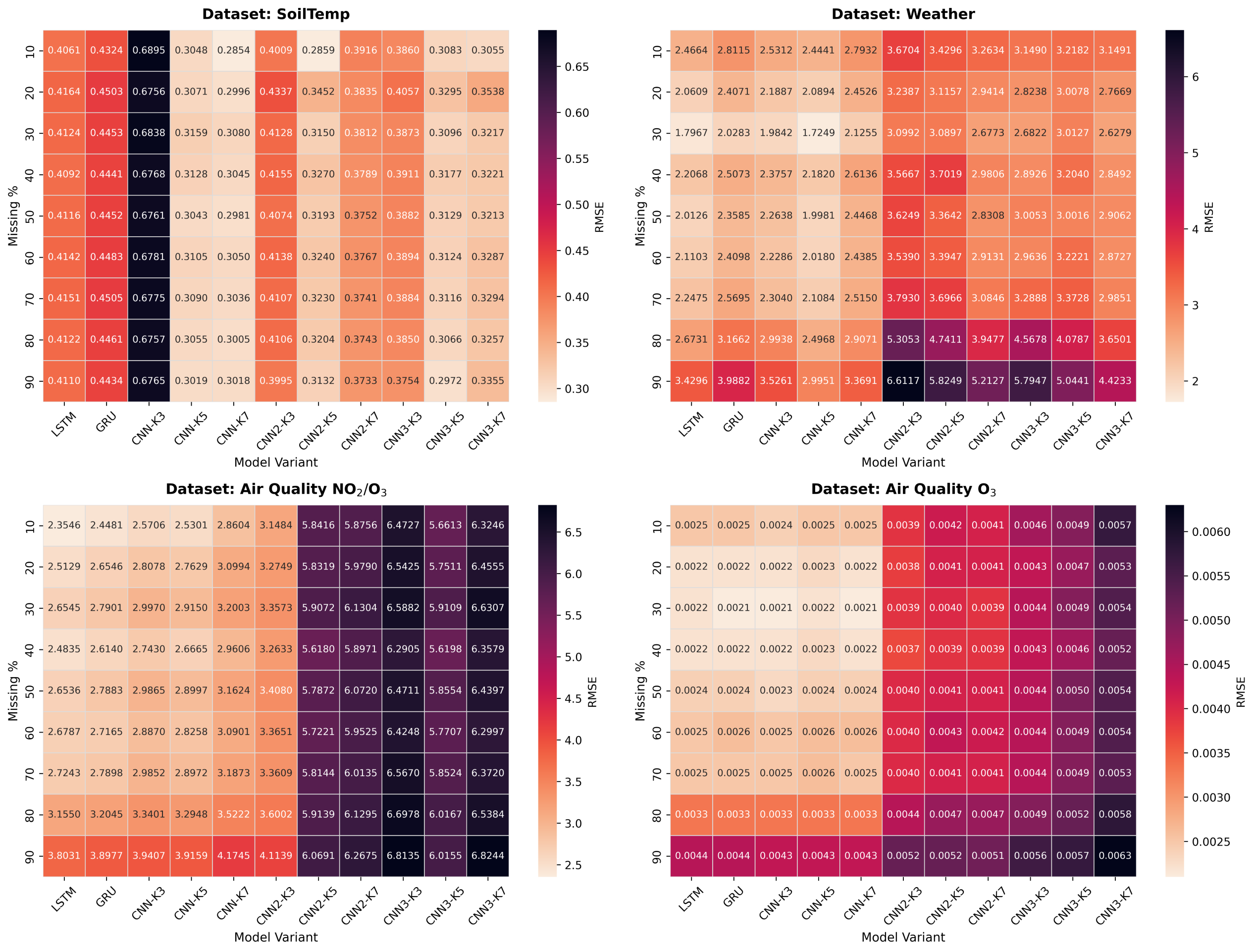}
	\caption{Robustness heatmap against RMSE values.}
  \label{rmse_heatmap}
\end{figure}

Figure~\ref{rmse_heatmap} presents the robustness heatmap using RMSE
as the grid value, summarising degradation patterns for all eleven configurations
across nine missingness levels and four datasets.
 
\textbf{LSTM} exhibits the most stable error floor on SoilTemp dataset (RMSE range:
0.406--0.411, $\Delta_{\text{90\%-10\%}}$ = 0.005) and competitive stability on
Weather dataset ($\Delta$ = 0.963) and $\mathrm{NO}_2/\mathrm{O}_3$ dataset ($\Delta$ = 1.449). This near-flat
degradation profile on SoilTemp, where RMSE is essentially constant from 10\% to
80\% before rising only at 90\%, suggests that the LSTM encoder maintains a
coherent internal representation of the temporal context even under aggressive
data removal, consistent with the role of the cell state as a long-range memory buffer.
\textbf{CNN-K5} demonstrates superior stability on Weather dataset compared to all other
models, with $\Delta$ = 0.551 against LSTM's 0.963 and GRU's 1.177. At 90\%
missingness on Weather dataset, CNN-K5 achieves RMSE = 2.995 while LSTM records 3.430 and
GRU records 3.988. This stability advantage may be attributed to the fixed
convolutional receptive field providing a consistent feature extraction strategy
regardless of the observed data density within the window, while recurrent
architectures may be more sensitive to the distribution of observed positions
within sparse windows.
 
\textbf{Multi-layer CNN variants} exhibit the most severe degradation on the
Weather and $\mathrm{NO}_2/\mathrm{O}_3$ datasets. CNN2-K3 on Weather dataset degrades from RMSE = 3.670 at
10\% to 6.612 at 90\% ($\Delta$ = 2.941), and CNN3-K3 from 3.149 to 5.795
($\Delta$ = 2.646). On $\mathrm{NO}_2/\mathrm{O}_3$, multi-layer CNN variants with $k \geq 5$ begin at
an already elevated error floor (RMSE $\approx$ 5.8--6.5 at 10\%) and degrade
further, albeit more slowly ($\Delta$ = 0.23--0.50), confirming that these
configurations fail structurally rather than through missingness-induced
degradation alone. The multi-layer CNN variants are under performing on this
metric. They offer neither better accuracy nor better robustness than any
recurrent or single-layer CNN configurations.
 
$\mathbf{O}_3$ dataset display the flattest and most uniform degradation profiles
across all architectures at $L = 1$ (RMSE range $2.5$--$4.4 \times 10^{-3}$),
confirming the low sensitivity of this dataset to architecture choice under all
missingness conditions tested.


\subsection{CNN Architectural Sensitivity Analysis}
\label{sec:res_cnn}
 
\begin{figure}
	\centering
	\includegraphics[scale=1.0]{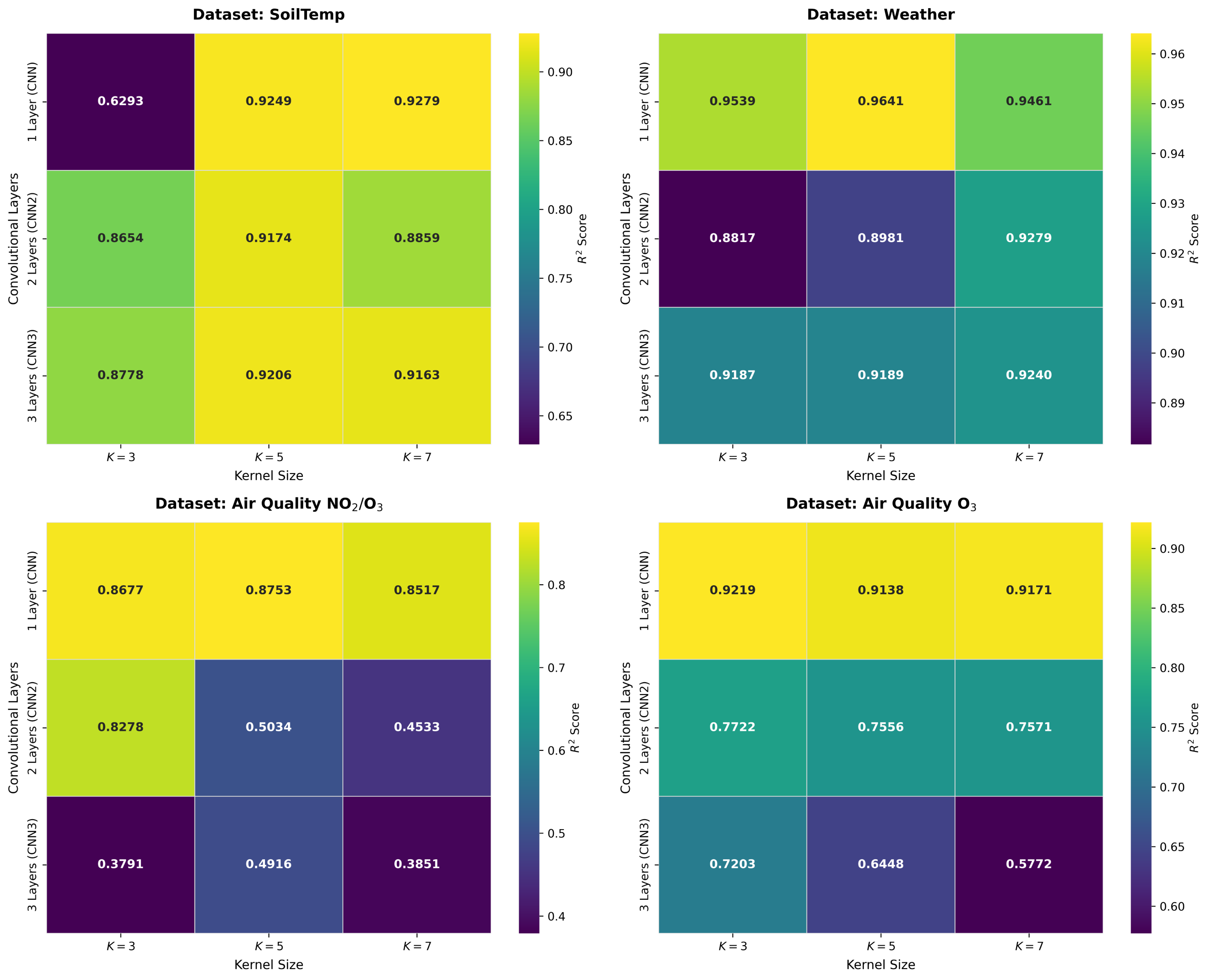}
	\caption{Ablation heatmap for $R^2$ Score at 50\% missingness level.}
  \label{ablation_hm_50}
\end{figure}

\begin{figure}
	\centering
	\includegraphics[scale=1.0]{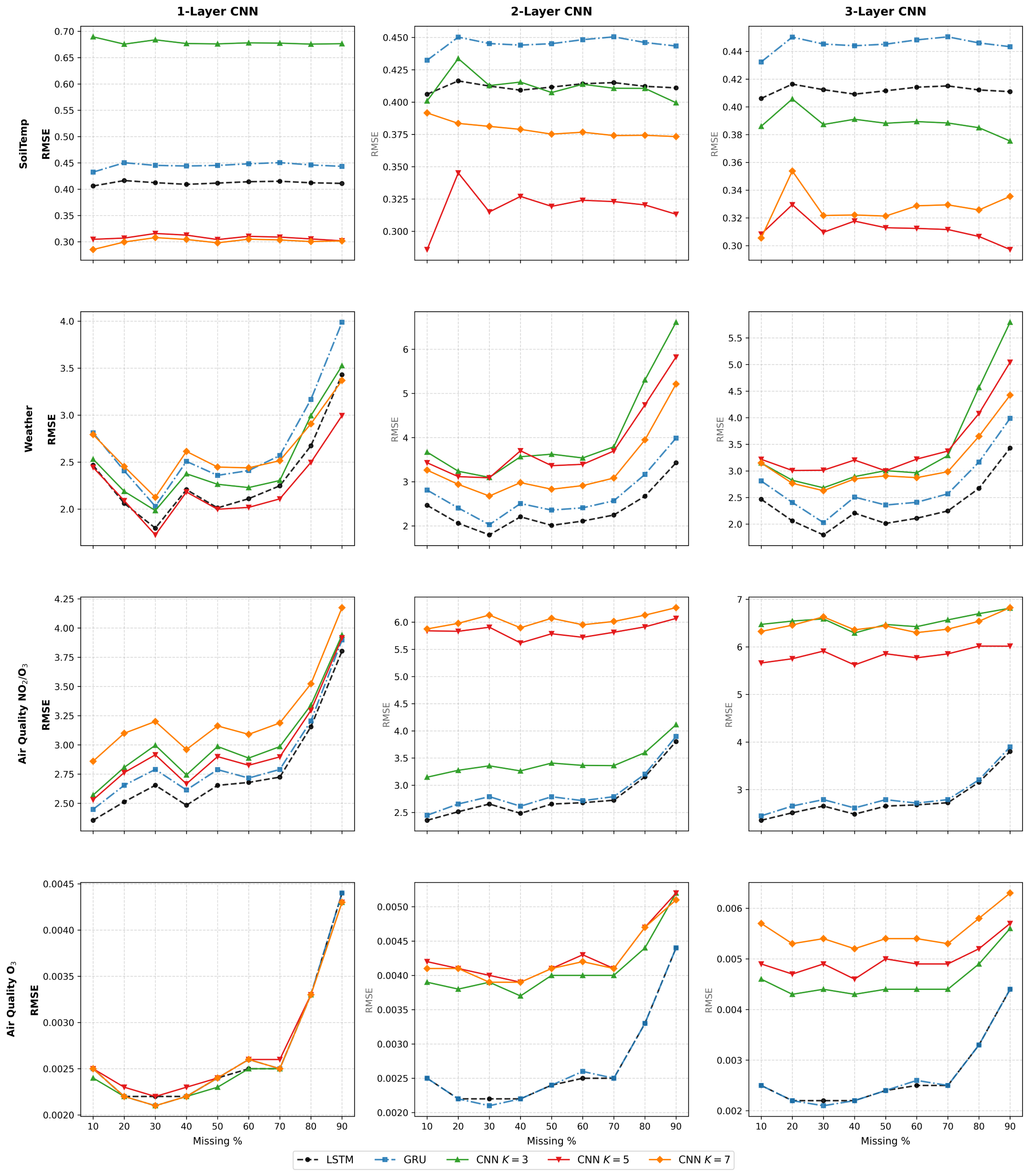}
	\caption{Kernel sensitivity trend compared to baselines for RMSE.}
  \label{kernel_rmse}
\end{figure}

Figure~\ref{kernel_rmse} shows the RMSE kernel sensitivity analysis for all CNN configurations grouped by depth across the four datasets, and Figure~\ref{ablation_hm_50} presents the 2$\times$2 ablation matrix heatmap (depth $\times$ kernel size) for each dataset at 50\% missingness. The corresponding kernel sensitivity plot for $R^2$ and ablation heatmap at 90\% missingness are provided in Appendix Figures~\ref{kernel_r2} and~\ref{ablation_hm_90} respectively.
 
At a single convolutional layer ($L = 1$), kernel size exhibits dataset-dependent effect. On SoilTemp and Weather datasets, CNN-K7 and CNN-K5 consistently perform better than CNN-K3 by substantial margins. Using Equation~\ref{eq:rf}, CNN-K3 has a receptive field of $\mathcal{R}(1, 3) = 3$, while CNN-K5 and CNN-K7 achieve $\mathcal{R} = 5$ and
$\mathcal{R} = 7$ respectively. These results indicate that a minimum temporal context of 5 steps is required for the attention mechanism to receive sufficiently informative features from the convolutional encoder on these datasets. On $\mathrm{NO}_2/\mathrm{O}_3$, the ordering at $L = 1$ is reversed. CNN-K5 and CNN-K3 outperform CNN-K7, suggesting that a wider single-layer kernel captures superior long-range correlations in this time series. On $\mathrm{O}_3$, all three $L = 1$ kernel sizes achieve near-identical
performance, indicating insensitivity to receptive field width for this dataset.
Increasing depth from $L = 1$ to $L = 2$ consistently degrades performance on three of the four datasets, and the magnitude of degradation grows with kernel size. 
This suggests that a narrow kernel at $L = 2$ preserves sufficient temporal resolution to partially maintain the attention module's discriminative capacity. Increasing depth further to $L = 3$ worsens performance in almost all cases relative to $L = 2$. The single exception is CNN3-K7 on Weather, which achieves a marginal benefit from additional depth with a wide kernel on this specific dataset. This exception does not extend to other datasets or other kernel sizes, and does not alter the conclusion that $L = 1$ is the optimal depth choice across the
configurations tested.
 
The depth penalty is consistent with the bounded receptive field argument formalised in Equation~\ref{eq:rf}. At $L = 2$, the convolutional encoder produces feature maps in which each position already aggregates information from a wider neighbourhood ($\mathcal{R}(2, 5) = 9$ versus $\mathcal{R}(1, 5) = 5$). While a larger effective receptive field might be expected to benefit the subsequent
attention module, the contrary is observed. The aggregated features presented to the attention layer carry less temporal resolution, reducing the module's capacity
to selectively attend to the most informative individual time steps. This effect is amplified when the convolutional kernel is wide ($k \geq 5$) and the target temporal series is complex ($\mathrm{NO}_2/\mathrm{O}_3$, Weather). The fine-grained temporal distinctions are critical for accurate imputation in such cases. The attention mechanism can partially compensate for missing recurrent memory when supplied with temporally-resolved features from a shallow encoder, but it cannot recover signal information that has been irreversibly merged by deep feature aggregation.


\subsection{Computational Complexity and Efficiency}
\label{sec:res_complexity}
 
\begin{figure}
	\centering
	\includegraphics[scale=1.0]{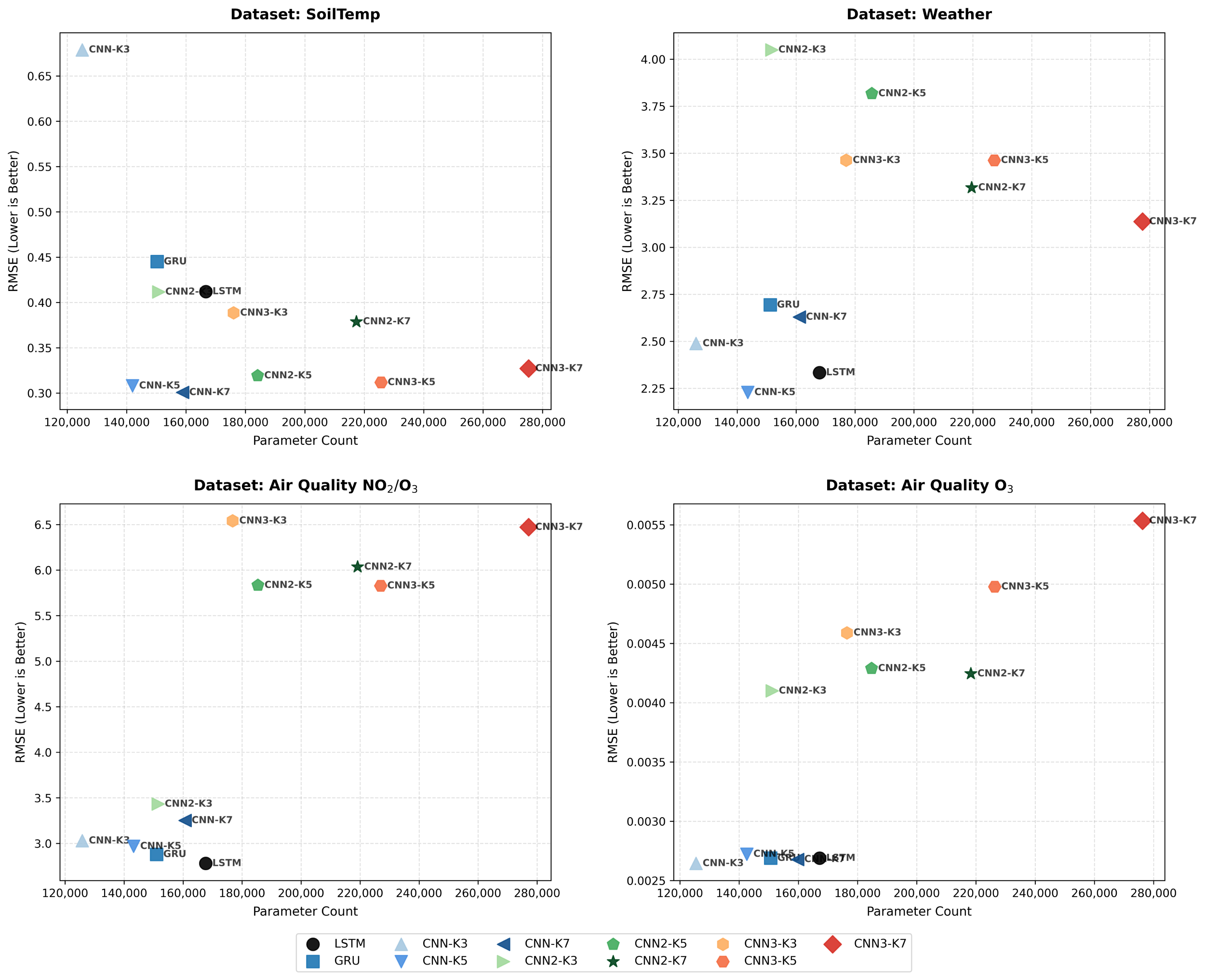}
	\caption{RMSE vs. Parameter Count for all four datasets.}
  \label{complexity_params}
\end{figure}

Table~\ref{tab:complexity_results} in Appendix reports parameter counts and FLOPs for all eleven configurations across all four datasets. Taking LSTM as the reference point, on SoilTemp dataset, LSTM's 166{,}657 parameters vs. GRU's 150{,}273 parameters, offer 9.8\% reduction, through the consolidated two-gate mechanism described in Section~\ref{sec:encoders}. Among CNN variants, CNN-K3 is the most parameter-efficient at 125{,}057 (a 25.0\% reduction), but this advantage is offset by its consistently poor accuracy on SoilTemp and Weather datasets. CNN-K5 achieves 141{,}953 parameters ($-$14.8\% vs.\ LSTM) and CNN-K7 achieves 158{,}849 ($-$4.7\%), both with superior accuracy on SoilTemp and Weather datasets. Multi-layer CNN variants progressively inflate parameter counts: CNN2-K5 at 184{,}065 ($+$10.4\%), CNN2-K7 at 217{,}345 ($+$30.4\%), CNN3-K5 at 225{,}665 ($+$35.4\%), and CNN3-K7 at 275{,}329 ($+$65.2\%), that too while achieving worse or equivalent accuracy to the single-layer configurations. These results are highlighted in Figure~\ref{complexity_params} through RMSE vs. Parameter Count scatter plot.

\begin{figure}
	\centering
	\includegraphics[scale=1.0]{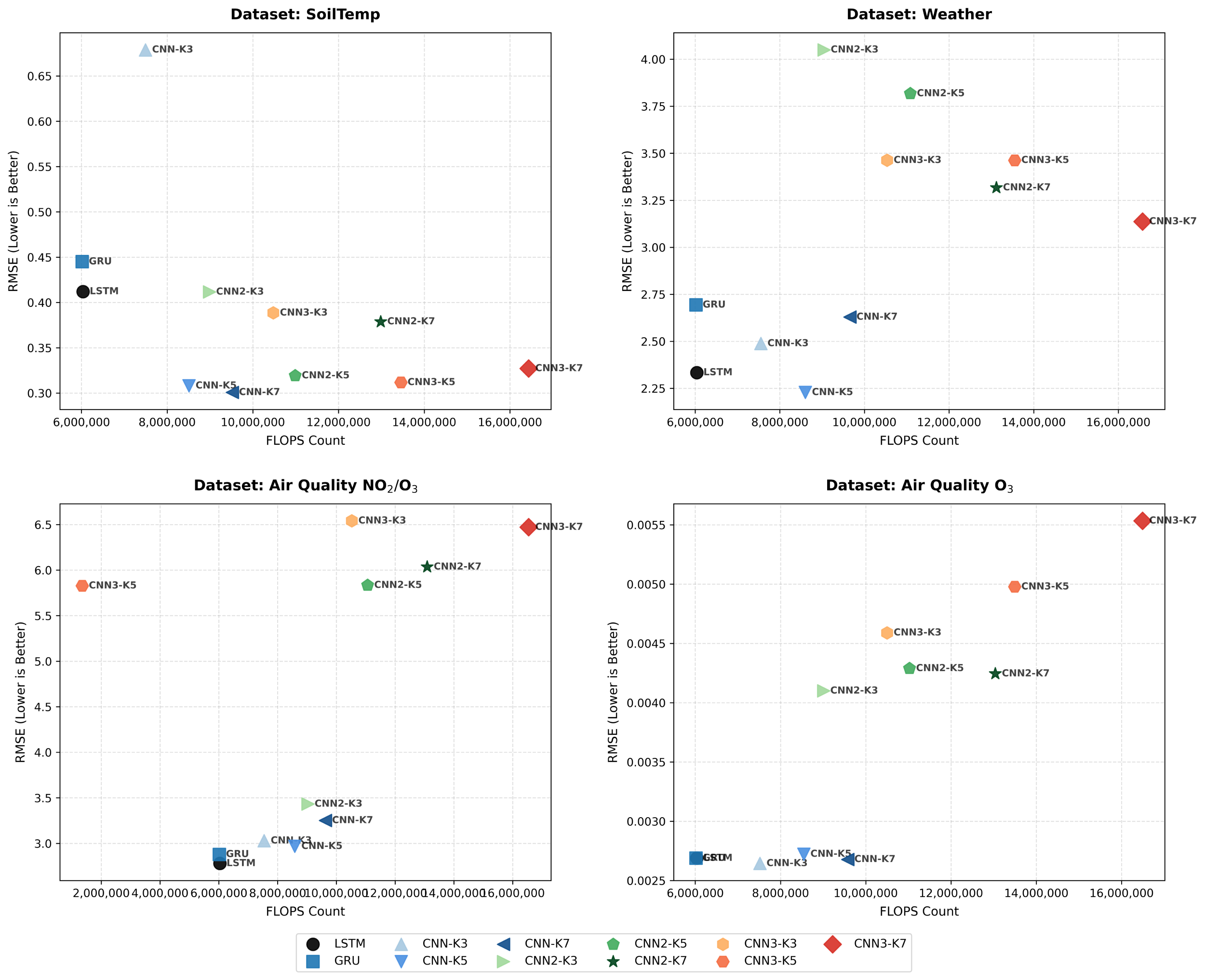}
	\caption{RMSE vs. FLOPs Count for all four datasets.}
  \label{complexity_flops}
\end{figure}

The FLOPs profile presented in Figure~\ref{complexity_flops} is counter-intuitive relative to a naive expectation that CNN models are computationally cheaper than recurrent ones. LSTM and GRU incur the lowest computational cost at 6{,}036{,}000 and 6{,}018{,}000 FLOPs respectively, with GRU marginally cheaper ($-$0.3\%). All CNN variants exceed this. CNN-K3 at 7{,}494{,}000 ($+$24.1\%), CNN-K5 at 8{,}507{,}000 ($+$40.9\%), and CNN-K7 at 9{,}521{,}000 ($+$57.7\%). The most expensive configurations are CNN3-K5 at
13{,}456{,}000 ($+$123\%) and CNN3-K7 at 16{,}435{,}000 ($+$172\%), the latter carrying over $2.7\times$ the computational cost of LSTM.


\section{Discussion}
\label{sec:discussion}
 
\begin{figure}
	\centering
	\includegraphics[scale=1.0]{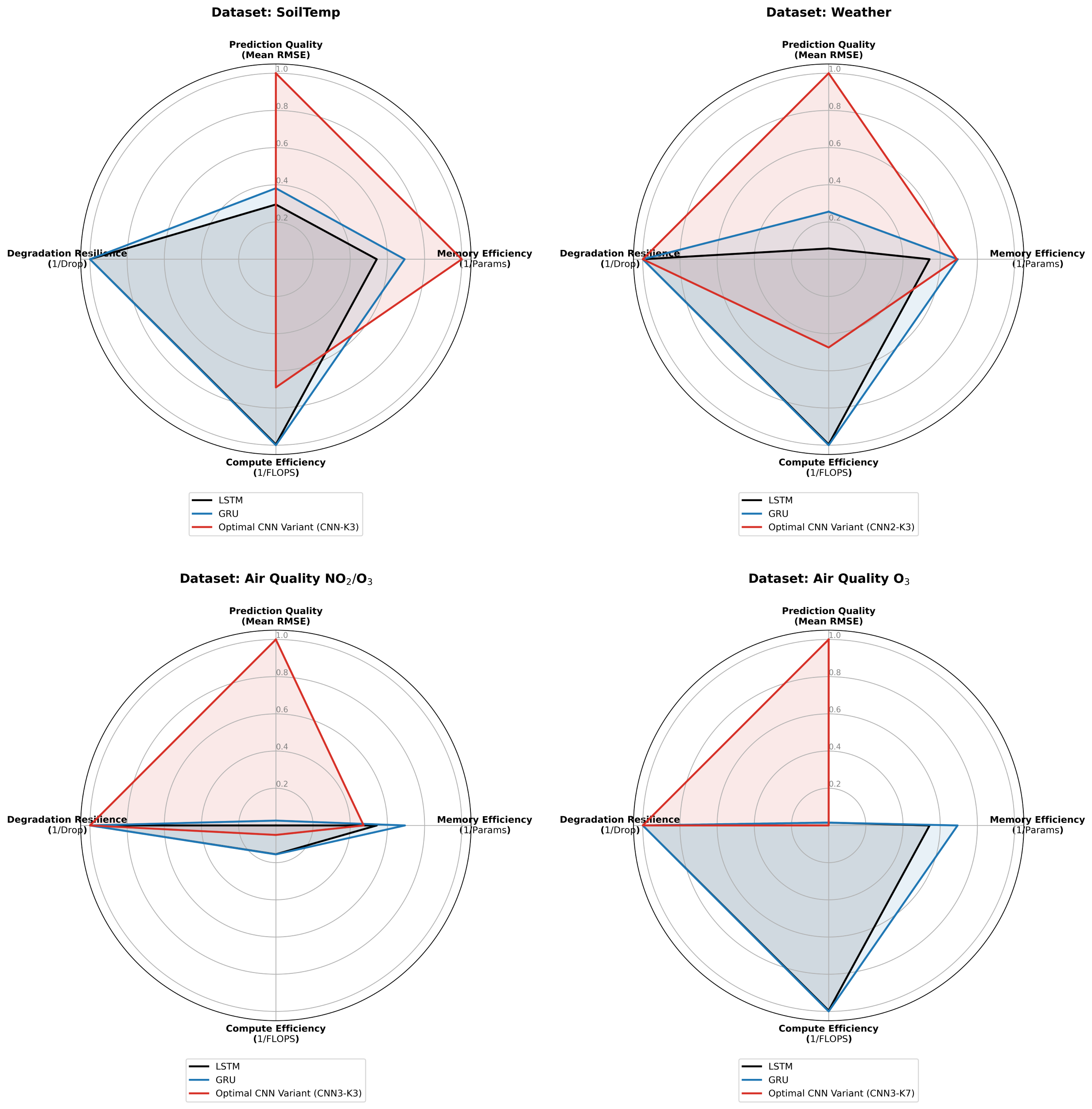}
	\caption{Radar chart comparing LSTM, GRU, and the optimal CNN configuration per dataset.}
  \label{radar}
\end{figure}

Figure~\ref{radar} presents the 2$\times$2 multi-panel radar chart comparing LSTM-MHA-LSTM, GRU-MHA-GRU, and the dataset-optimal CNN configuration across three normalised axes: imputation accuracy (inverted normalised mean RMSE),
parameter efficiency (inverted normalised parameter count), and stability under missingness (computed as $1 - \Delta\text{RMSE}_{10\rightarrow 90\%}$).
While considering GRU as a replacemnet of LSTM, GRU is a viable but not equivalent substitute for LSTM within the sandwiched attention framework. It consistently reduces parameter count and FLOPs, but incurs a mean RMSE penalty of 8.1\% on SoilTemp, 15.5\% on Weather, and 3.5\% on $\mathrm{NO}_2/\mathrm{O}_3$. On O3, the difference is negligible. The performance penalty is therefore dataset-dependent. On temporally structured, spectrally simple datasets such as $\mathrm{O}_3$, GRU is an acceptable substitute. However, on datasets with richer temporal dynamics (Weather, SoilTemp), the results suggest that LSTM's explicit cell-state mechanism may provide advantages for some temporal patterns. The radar chart confirms this pattern. GRU scores comparably to LSTM on the parameter efficiency axis but falls short on the accuracy axis for Weather and $\mathrm{NO}_2/\mathrm{O}_3$ datasets.
 
A shallow CNN encoder ($L = 1$) with appropriate kernel size ($k \geq 5$) does not merely approximate recurrent performance, it exceeds it on two of four datasets. CNN-K7 achieves the best mean RMSE across all nine missingness levels for SoilTemp dataset, and CNN-K5 achieves the best mean RMSE on Weather dataset. On $\mathrm{NO}_2/\mathrm{O}_3$ and $\mathrm{O}_3$, LSTM remains the strongest single encoder, although CNN-K5 ($L = 1$) approaches within 6.7\% of LSTM's mean RMSE on $\mathrm{NO}_2/\mathrm{O}_3$ dataset. However, this conclusion is conditional on the depth constraint. The attention mechanism provides effective global context aggregation across the input window for a shallow convolutional encoder precisely because the features fed into it retain sufficient temporal resolution for selective attention to be meaningful. When depth increases to
$L = 2$ or $L = 3$, the features become overly aggregated and the attention module loses its discriminative capacity, resulting in the catastrophic performance collapse observed on $\mathrm{NO}_2/\mathrm{O}_3$ and Weather datasets. Therefore, \emph{a single convolutional layer with $k \in \{5, 7\}$ can serve as an effective substitute for recurrent memory within the sandwiched attention framework on
environmental IoT datasets, provided the convolutional receptive field is matched to the temporal scale of the target series.} Increasing $L$ beyond 1 consistently and substantially degrades performance while simultaneously increasing both parameter count and FLOPs. Single-layer CNN configurations performed best across all the evaluated datasets and hyperparameter settings. Within $L = 1$, the optimal kernel size is dataset-dependent.
\subsection{Practical Recommendations and Limitations}
 
The comparative evaluation provides several practical insights into the selection of temporal-processing architectures for attention-based multivariate sensor data imputation.
\begin{itemize}
    \item \textbf{Accuracy-oriented architecture selection}: LSTM-MHA-LSTM provides a strong baseline for applications in which imputation accuracy is the primary requirement. It achieves the lowest mean RMSE on the $\mathrm{NO}_2/\mathrm{O}_3$ and $\mathrm{O}_3$ datasets while maintaining competitive performance on SoilTemp and Weather. However, its performance advantage is not universal, indicating that recurrent memory is not necessarily the most effective temporal-processing mechanism for every environmental sensing scenario. 
    \item \textbf{Convolutional alternatives for dataset-specific imputation}: Shallow convolutional architectures offer competitive or superior accuracy on selected datasets. In particular, the single-layer CNN-K7 configuration achieves the lowest mean RMSE on SoilTemp, while CNN-K5 performs best on Weather. These results indicate that local convolutional representations, when combined with multi-head attention, can provide effective alternatives to recurrent temporal processing. The optimal kernel size nevertheless depends on the characteristics of the target dataset, and the results do not establish a universally optimal convolutional configuration.
    \item \textbf{Parameter-efficient architecture selection}: GRU-MHA-GRU reduces parameter count by approximately 9.8\% relative to LSTM-MHA-LSTM, although these savings are accompanied by dataset-dependent increases in RMSE. GRU therefore represents a potential alternative when model parameter storage is an important consideration and moderate reductions in reconstruction accuracy are acceptable. However, the relatively small reduction in FLOPs indicates that parameter savings do not necessarily translate into proportional reductions in inference computation. 
    \item \textbf{Convolutional depth and architectural efficiency}: Across the investigated configurations, single-layer CNN architectures consistently outperform their deeper counterparts. Increasing convolutional depth from one to two or three layers increases computational complexity without providing corresponding improvements in imputation accuracy. This finding suggests that additional convolutional processing may be unnecessary within the evaluated attention-based framework. Further representation-level analysis would be required to establish whether the observed degradation arises from excessive feature aggregation, optimisation difficulties, or interactions with the attention mechanism.
    \item \textbf{Robustness under severe missingness}: The evaluation across missingness ratios from 10\% to 90\% demonstrates that architecture-dependent performance differences persist under varying degrees of data loss. These results support evaluating imputation architectures across multiple missingness levels rather than selecting models solely from low-missingness performance.
    \item \textbf{Limitations and future research}: The findings are based on four environmental datasets and the investigated architectural configurations, limiting their direct generalisation to other sensing domains. Computational efficiency is assessed through parameter counts and FLOPs rather than hardware-level latency, energy consumption, or peak memory usage. Furthermore, the framework reconstructs a single target channel at each prediction step, and the input window size is fixed across datasets. Future work should investigate joint multi-channel reconstruction, adaptive temporal windows, alternative missingness mechanisms, and deployment-level performance on resource-constrained hardware. Additional analysis of intermediate representations and attention behaviour could also clarify the mechanisms underlying the observed differences between shallow and deeper convolutional architectures.
\end{itemize}

\section{Conclusions}
This study conducted a systematic investigation of temporal encoder design within a unified attention-based framework for multivariate environmental IoT time-series imputation. By evaluating LSTM-, GRU-, and CNN-based encoders under identical training conditions across four datasets and testing for nine missingness levels, the study isolated the impact of encoder architecture on both predictive performance and computational efficiency.

The results reveal that encoder choice remains a critical factor even when a common multi-head attention mechanism is employed. LSTM consistently provides the strongest overall performance on datasets with complex temporal dependencies, while GRU offers a modest reduction in parameter count at the expense of reduced imputation accuracy. Most notably, shallow CNN encoders with kernel sizes of 5--7 demonstrate competitive or superior performance on selected datasets while requiring fewer parameters, indicating that recurrent memory is not always necessary when attention mechanisms are combined with appropriately configured convolutional feature extractors. However, increasing CNN depth consistently degrades performance and eliminates any efficiency benefits.

These findings provide new insights about the interaction between temporal representation learning and attention mechanisms in time-series imputation. The proposed controlled evaluation framework offers evidence-based guidance for selecting encoder architectures that balance accuracy and computational cost in real-world environmental IoT monitoring applications.

\printcredits
\section*{Declaration of competing interests}
The authors declare that they have no known competing interests that could have appeared to influence the work reported in this paper.


\appendix
\section{Root Mean Square Error (RMSE) performance comparison}
\setcounter{table}{0}
\renewcommand{\thetable}{\thesection\arabic{table}}
\begin{table}[width=\linewidth,cols=12,pos=h]
\caption{RMSE across different missing data percentages ($10\%$ to $90\%$) for the SoilTemp dataset.}
\label{tab:rmse_soiltemp}
\scriptsize
\begin{tabular*}{\tblwidth}{@{}CCCCCCCCCCCC@{}}
\toprule
\textbf{Missing (\%)} & \textbf{LSTM} & \textbf{GRU} & \textbf{CNN-K3} & \textbf{CNN-K5} & \textbf{CNN-K7} & \textbf{CNN2-K3} & \textbf{CNN2-K5} & \textbf{CNN2-K7} & \textbf{CNN3-K3} & \textbf{CNN3-K5} & \textbf{CNN3-K7} \\
\midrule
10 & 0.4061 & 0.4324 & 0.6895 & 0.3048 & 0.2854 & 0.4009 & 0.2859 & 0.3916 & 0.3860 & 0.3083 & 0.3055 \\
20 & 0.4164 & 0.4503 & 0.6756 & 0.3071 & 0.2996 & 0.4337 & 0.3452 & 0.3835 & 0.4057 & 0.3295 & 0.3538 \\
30 & 0.4124 & 0.4453 & 0.6838 & 0.3159 & 0.3080 & 0.4128 & 0.3150 & 0.3812 & 0.3873 & 0.3096 & 0.3217 \\
40 & 0.4092 & 0.4441 & 0.6768 & 0.3128 & 0.3045 & 0.4155 & 0.3270 & 0.3789 & 0.3911 & 0.3177 & 0.3221 \\
50 & 0.4116 & 0.4452 & 0.6761 & 0.3043 & 0.2981 & 0.4074 & 0.3193 & 0.3752 & 0.3882 & 0.3129 & 0.3213 \\
60 & 0.4142 & 0.4483 & 0.6781 & 0.3105 & 0.3050 & 0.4138 & 0.3240 & 0.3767 & 0.3894 & 0.3124 & 0.3287 \\
70 & 0.4151 & 0.4505 & 0.6775 & 0.3090 & 0.3036 & 0.4107 & 0.3230 & 0.3741 & 0.3884 & 0.3116 & 0.3294 \\
80 & 0.4122 & 0.4461 & 0.6757 & 0.3055 & 0.3005 & 0.4106 & 0.3204 & 0.3743 & 0.3850 & 0.3066 & 0.3257 \\
90 & 0.4110 & 0.4434 & 0.6765 & 0.3019 & 0.3018 & 0.3995 & 0.3132 & 0.3733 & 0.3754 & 0.2972 & 0.3355 \\
\bottomrule
\end{tabular*}
\end{table}
\begin{table}[width=\linewidth,cols=12,pos=h]
\caption{RMSE across different missing data percentages ($10\%$ to $90\%$) for the Weather dataset.}
\label{tab:rmse_weather}
\scriptsize
\begin{tabular*}{\tblwidth}{@{}CCCCCCCCCCCC@{}}
\toprule
\textbf{Missing (\%)} & \textbf{LSTM} & \textbf{GRU} & \textbf{CNN-K3} & \textbf{CNN-K5} & \textbf{CNN-K7} & \textbf{CNN2-K3} & \textbf{CNN2-K5} & \textbf{CNN2-K7} & \textbf{CNN3-K3} & \textbf{CNN3-K5} & \textbf{CNN3-K7} \\
\midrule
10 & 2.4664 & 2.8115 & 2.5312 & 2.4441 & 2.7932 & 3.6704 & 3.4296 & 3.2634 & 3.1490 & 3.2182 & 3.1491 \\
20 & 2.0609 & 2.4071 & 2.1887 & 2.0894 & 2.4526 & 3.2387 & 3.1157 & 2.9414 & 2.8238 & 3.0078 & 2.7669 \\
30 & 1.7967 & 2.0283 & 1.9842 & 1.7249 & 2.1255 & 3.0992 & 3.0897 & 2.6773 & 2.6822 & 3.0127 & 2.6279 \\
40 & 2.2068 & 2.5073 & 2.3757 & 2.1820 & 2.6136 & 3.5667 & 3.7019 & 2.9806 & 2.8926 & 3.2040 & 2.8492 \\
50 & 2.0126 & 2.3585 & 2.2638 & 1.9981 & 2.4468 & 3.6249 & 3.3642 & 2.8308 & 3.0053 & 3.0016 & 2.9062 \\
60 & 2.1103 & 2.4098 & 2.2286 & 2.0180 & 2.4385 & 3.5390 & 3.3947 & 2.9131 & 2.9636 & 3.2221 & 2.8727 \\
70 & 2.2475 & 2.5695 & 2.3040 & 2.1084 & 2.5150 & 3.7930 & 3.6966 & 3.0846 & 3.2888 & 3.3728 & 2.9851 \\
80 & 2.6731 & 3.1662 & 2.9938 & 2.4968 & 2.9071 & 5.3053 & 4.7411 & 3.9477 & 4.5678 & 4.0787 & 3.6501 \\
90 & 3.4296 & 3.9882 & 3.5261 & 2.9951 & 3.3691 & 6.6117 & 5.8249 & 5.2127 & 5.7947 & 5.0441 & 4.4233 \\
\bottomrule
\end{tabular*}
\end{table}
\begin{table}[width=\linewidth,cols=12,pos=h]
\caption{RMSE across different missing data percentages ($10\%$ to $90\%$) for the $\mathrm{NO}_2/\mathrm{O}_3$ dataset.}
\label{tab:rmse_no2o3}
\scriptsize
\begin{tabular*}{\tblwidth}{@{}CCCCCCCCCCCC@{}}
\toprule
\textbf{Missing (\%)} & \textbf{LSTM} & \textbf{GRU} & \textbf{CNN-K3} & \textbf{CNN-K5} & \textbf{CNN-K7} & \textbf{CNN2-K3} & \textbf{CNN2-K5} & \textbf{CNN2-K7} & \textbf{CNN3-K3} & \textbf{CNN3-K5} & \textbf{CNN3-K7} \\
\midrule
10 & 2.3546 & 2.4481 & 2.5706 & 2.5301 & 2.8604 & 3.1484 & 5.8416 & 5.8756 & 6.4727 & 5.6613 & 6.3246 \\
20 & 2.5129 & 2.6546 & 2.8078 & 2.7629 & 3.0994 & 3.2749 & 5.8319 & 5.9790 & 6.5425 & 5.7511 & 6.4555 \\
30 & 2.6545 & 2.7901 & 2.9970 & 2.9150 & 3.2003 & 3.3573 & 5.9072 & 6.1304 & 6.5882 & 5.9109 & 6.6307 \\
40 & 2.4835 & 2.6140 & 2.7430 & 2.6665 & 2.9606 & 3.2633 & 5.6180 & 5.8971 & 6.2905 & 5.6198 & 6.3579 \\
50 & 2.6536 & 2.7883 & 2.9865 & 2.8997 & 3.1624 & 3.4080 & 5.7872 & 6.0720 & 6.4711 & 5.8554 & 6.4397 \\
60 & 2.6787 & 2.7165 & 2.8870 & 2.8258 & 3.0901 & 3.3651 & 5.7221 & 5.9525 & 6.4248 & 5.7707 & 6.2997 \\
70 & 2.7243 & 2.7898 & 2.9852 & 2.8972 & 3.1873 & 3.3609 & 5.8144 & 6.0135 & 6.5670 & 5.8524 & 6.3720 \\
80 & 3.1550 & 3.2045 & 3.3401 & 3.2948 & 3.5222 & 3.6002 & 5.9139 & 6.1295 & 6.6978 & 6.0167 & 6.5384 \\
90 & 3.8031 & 3.8977 & 3.9407 & 3.9159 & 4.1745 & 4.1139 & 6.0691 & 6.2675 & 6.8135 & 6.0155 & 6.8244 \\
\bottomrule
\end{tabular*}
\end{table}

\begin{table}[width=\linewidth,cols=12,pos=h]
\caption{RMSE across different missing data percentages ($10\%$ to $90\%$) for the $\mathrm{O}_3$ dataset.}
\label{tab:rmse_o3}
\scriptsize
\begin{tabular*}{\tblwidth}{@{}CCCCCCCCCCCC@{}}
\toprule
\textbf{Missing (\%)} & \textbf{LSTM} & \textbf{GRU} & \textbf{CNN-K3} & \textbf{CNN-K5} & \textbf{CNN-K7} & \textbf{CNN2-K3} & \textbf{CNN2-K5} & \textbf{CNN2-K7} & \textbf{CNN3-K3} & \textbf{CNN3-K5} & \textbf{CNN3-K7} \\
\midrule
10 & 0.0025 & 0.0025 & 0.0024 & 0.0025 & 0.0025 & 0.0039 & 0.0042 & 0.0041 & 0.0046 & 0.0049 & 0.0057 \\
20 & 0.0022 & 0.0022 & 0.0022 & 0.0023 & 0.0022 & 0.0038 & 0.0041 & 0.0041 & 0.0043 & 0.0047 & 0.0053 \\
30 & 0.0022 & 0.0021 & 0.0021 & 0.0022 & 0.0021 & 0.0039 & 0.0040 & 0.0039 & 0.0044 & 0.0049 & 0.0054 \\
40 & 0.0022 & 0.0022 & 0.0022 & 0.0023 & 0.0022 & 0.0037 & 0.0039 & 0.0039 & 0.0043 & 0.0046 & 0.0052 \\
50 & 0.0024 & 0.0024 & 0.0023 & 0.0024 & 0.0024 & 0.0040 & 0.0041 & 0.0041 & 0.0044 & 0.0050 & 0.0054 \\
60 & 0.0025 & 0.0026 & 0.0025 & 0.0026 & 0.0026 & 0.0040 & 0.0043 & 0.0042 & 0.0044 & 0.0049 & 0.0054 \\
70 & 0.0025 & 0.0025 & 0.0025 & 0.0026 & 0.0025 & 0.0040 & 0.0041 & 0.0041 & 0.0044 & 0.0049 & 0.0053 \\
80 & 0.0033 & 0.0033 & 0.0033 & 0.0033 & 0.0033 & 0.0044 & 0.0047 & 0.0047 & 0.0049 & 0.0052 & 0.0058 \\
90 & 0.0044 & 0.0044 & 0.0043 & 0.0043 & 0.0043 & 0.0052 & 0.0052 & 0.0051 & 0.0056 & 0.0057 & 0.0063 \\
\bottomrule
\end{tabular*}
\end{table}

\FloatBarrier

\section{Mean Absolute Error (MAE) performance comparison}

\setcounter{figure}{0}
\renewcommand{\thefigure}{\thesection\arabic{figure}}
\setcounter{table}{0}
\renewcommand{\thetable}{\thesection\arabic{table}}
\begin{table}[width=\linewidth,cols=12,pos=h]
\caption{MAE across different missing data percentages ($10\%$ to $90\%$) for the SoilTemp dataset.}
\label{tab:mae_soiltemp}
\scriptsize
\begin{tabular*}{\tblwidth}{@{}CCCCCCCCCCCC@{}}
\toprule
\textbf{Missing (\%)} & \textbf{LSTM} & \textbf{GRU} & \textbf{CNN-K3} & \textbf{CNN-K5} & \textbf{CNN-K7} & \textbf{CNN2-K3} & \textbf{CNN2-K5} & \textbf{CNN2-K7} & \textbf{CNN3-K3} & \textbf{CNN3-K5} & \textbf{CNN3-K7} \\
\midrule
10 & 0.3395 & 0.3598 & 0.5803 & 0.2309 & 0.2231 & 0.3143 & 0.2178 & 0.3422 & 0.3037 & 0.2486 & 0.1953 \\
20 & 0.3431 & 0.3690 & 0.5622 & 0.2256 & 0.2297 & 0.3359 & 0.2469 & 0.3367 & 0.3088 & 0.2527 & 0.2187 \\
30 & 0.3395 & 0.3641 & 0.5724 & 0.2372 & 0.2410 & 0.3186 & 0.2369 & 0.3359 & 0.3024 & 0.2417 & 0.2024 \\
40 & 0.3375 & 0.3646 & 0.5660 & 0.2341 & 0.2358 & 0.3159 & 0.2393 & 0.3344 & 0.3030 & 0.2431 & 0.2001 \\
50 & 0.3426 & 0.3690 & 0.5713 & 0.2301 & 0.2313 & 0.3140 & 0.2340 & 0.3317 & 0.3015 & 0.2408 & 0.2002 \\
60 & 0.3439 & 0.3690 & 0.5685 & 0.2335 & 0.2364 & 0.3161 & 0.2380 & 0.3326 & 0.3008 & 0.2410 & 0.2046 \\
70 & 0.3446 & 0.3715 & 0.5691 & 0.2320 & 0.2348 & 0.3165 & 0.2383 & 0.3297 & 0.3010 & 0.2408 & 0.2060 \\
80 & 0.3428 & 0.3677 & 0.5669 & 0.2272 & 0.2322 & 0.3149 & 0.2341 & 0.3300 & 0.2997 & 0.2379 & 0.2011 \\
90 & 0.3431 & 0.3662 & 0.5693 & 0.2255 & 0.2363 & 0.3079 & 0.2290 & 0.3325 & 0.2985 & 0.2320 & 0.2117 \\
\bottomrule
\end{tabular*}
\end{table}

\begin{table}[width=\linewidth,cols=12,pos=h]
\caption{MAE across different missing data percentages ($10\%$ to $90\%$) for the Weather dataset.}
\label{tab:mae_weather}
\scriptsize
\begin{tabular*}{\tblwidth}{@{}CCCCCCCCCCCC@{}}
\toprule
\textbf{Missing (\%)} & \textbf{LSTM} & \textbf{GRU} & \textbf{CNN-K3} & \textbf{CNN-K5} & \textbf{CNN-K7} & \textbf{CNN2-K3} & \textbf{CNN2-K5} & \textbf{CNN2-K7} & \textbf{CNN3-K3} & \textbf{CNN3-K5} & \textbf{CNN3-K7} \\
\midrule
10 & 1.4779 & 1.9343 & 1.5928 & 1.4817 & 1.8779 & 2.7026 & 2.3531 & 2.3118 & 2.1370 & 2.2363 & 2.3181 \\
20 & 1.3291 & 1.7192 & 1.5047 & 1.3755 & 1.7319 & 2.3375 & 2.1675 & 2.1642 & 2.0087 & 2.1608 & 2.0811 \\
30 & 1.3285 & 1.5653 & 1.4850 & 1.3173 & 1.6365 & 2.3167 & 2.0980 & 2.0168 & 1.9592 & 2.2123 & 2.0286 \\
40 & 1.4420 & 1.7502 & 1.6293 & 1.4319 & 1.8529 & 2.6354 & 2.3717 & 2.1518 & 1.9914 & 2.3015 & 2.1392 \\
50 & 1.4573 & 1.7841 & 1.6373 & 1.4436 & 1.8511 & 2.6899 & 2.3221 & 2.1070 & 2.1521 & 2.2274 & 2.2075 \\
60 & 1.4902 & 1.7844 & 1.5947 & 1.4459 & 1.8123 & 2.6370 & 2.3468 & 2.1560 & 2.1448 & 2.3235 & 2.1721 \\
70 & 1.6062 & 1.9187 & 1.6953 & 1.5195 & 1.8783 & 2.8980 & 2.5843 & 2.2920 & 2.4714 & 2.5125 & 2.2907 \\
80 & 1.8381 & 2.3087 & 2.1301 & 1.7548 & 2.1593 & 3.8451 & 3.3780 & 2.8801 & 3.2590 & 2.8851 & 2.6943 \\
90 & 2.5156 & 2.9927 & 2.6284 & 2.1917 & 2.5292 & 5.0539 & 4.3273 & 3.9017 & 4.3485 & 3.8680 & 3.3547 \\
\bottomrule
\end{tabular*}
\end{table}

\begin{table}[width=\linewidth,cols=12,pos=h]
\caption{MAE across different missing data percentages ($10\%$ to $90\%$) for the $\mathrm{NO}_2/\mathrm{O}_3$ dataset.}
\label{tab:mae_no2o3}
\scriptsize
\begin{tabular*}{\tblwidth}{@{}CCCCCCCCCCCC@{}}
\toprule
\textbf{Missing (\%)} & \textbf{LSTM} & \textbf{GRU} & \textbf{CNN-K3} & \textbf{CNN-K5} & \textbf{CNN-K7} & \textbf{CNN2-K3} & \textbf{CNN2-K5} & \textbf{CNN2-K7} & \textbf{CNN3-K3} & \textbf{CNN3-K5} & \textbf{CNN3-K7} \\
\midrule
10 & 1.7788 & 1.7939 & 1.9208 & 1.8941 & 2.0861 & 2.4094 & 4.6843 & 4.4939 & 4.7176 & 4.5038 & 4.8386 \\
20 & 1.8398 & 1.9297 & 2.0575 & 2.0333 & 2.2581 & 2.4858 & 4.7285 & 4.6547 & 4.8656 & 4.4563 & 4.9163 \\
30 & 1.9346 & 2.0304 & 2.1549 & 2.1210 & 2.3233 & 2.5604 & 4.8445 & 4.8487 & 4.9410 & 4.6673 & 5.1494 \\
40 & 1.8207 & 1.9113 & 2.0201 & 1.9400 & 2.1691 & 2.4814 & 4.5538 & 4.6053 & 4.7939 & 4.4405 & 4.9236 \\
50 & 1.9356 & 2.0253 & 2.1720 & 2.1310 & 2.3188 & 2.6192 & 4.6958 & 4.7304 & 4.8577 & 4.5979 & 4.9656 \\
60 & 1.9432 & 1.9795 & 2.1218 & 2.0702 & 2.2641 & 2.5472 & 4.6263 & 4.6314 & 4.7978 & 4.4654 & 4.9004 \\
70 & 2.0343 & 2.0878 & 2.2189 & 2.1620 & 2.3728 & 2.5863 & 4.7424 & 4.6883 & 4.9206 & 4.6144 & 4.9628 \\
80 & 2.2697 & 2.3185 & 2.4306 & 2.3984 & 2.5685 & 2.7305 & 4.7738 & 4.7698 & 5.0482 & 4.7173 & 5.1096 \\
90 & 2.8194 & 2.8824 & 2.9489 & 2.9279 & 3.1285 & 3.1604 & 4.9173 & 4.9022 & 5.1258 & 4.7312 & 5.4237 \\
\bottomrule
\end{tabular*}
\end{table}
\begin{table}[width=\linewidth,cols=12,pos=h]
\caption{MAE across different missing data percentages ($10\%$ to $90\%$) for the $\mathrm{O}_3$ dataset.}
\label{tab:mae_o3}
\scriptsize
\begin{tabular*}{\tblwidth}{@{}CCCCCCCCCCCC@{}}
\toprule
\textbf{Missing (\%)} & \textbf{LSTM} & \textbf{GRU} & \textbf{CNN-K3} & \textbf{CNN-K5} & \textbf{CNN-K7} & \textbf{CNN2-K3} & \textbf{CNN2-K5} & \textbf{CNN2-K7} & \textbf{CNN3-K3} & \textbf{CNN3-K5} & \textbf{CNN3-K7} \\
\midrule
10 & 0.0014 & 0.0014 & 0.0015 & 0.0015 & 0.0014 & 0.0028 & 0.0032 & 0.0031 & 0.0034 & 0.0039 & 0.0039 \\
20 & 0.0013 & 0.0013 & 0.0014 & 0.0014 & 0.0013 & 0.0027 & 0.0032 & 0.0031 & 0.0033 & 0.0037 & 0.0037 \\
30 & 0.0013 & 0.0013 & 0.0014 & 0.0014 & 0.0014 & 0.0028 & 0.0031 & 0.0030 & 0.0034 & 0.0039 & 0.0038 \\
40 & 0.0013 & 0.0014 & 0.0015 & 0.0014 & 0.0014 & 0.0027 & 0.0031 & 0.0030 & 0.0033 & 0.0038 & 0.0036 \\
50 & 0.0015 & 0.0015 & 0.0015 & 0.0016 & 0.0015 & 0.0029 & 0.0032 & 0.0031 & 0.0034 & 0.0040 & 0.0038 \\
60 & 0.0015 & 0.0015 & 0.0016 & 0.0016 & 0.0015 & 0.0029 & 0.0033 & 0.0031 & 0.0034 & 0.0039 & 0.0037 \\
70 & 0.0015 & 0.0016 & 0.0017 & 0.0017 & 0.0016 & 0.0030 & 0.0032 & 0.0031 & 0.0034 & 0.0039 & 0.0037 \\
80 & 0.0020 & 0.0020 & 0.0021 & 0.0021 & 0.0020 & 0.0033 & 0.0036 & 0.0035 & 0.0038 & 0.0042 & 0.0041 \\
90 & 0.0028 & 0.0028 & 0.0029 & 0.0028 & 0.0028 & 0.0039 & 0.0041 & 0.0038 & 0.0042 & 0.0045 & 0.0045 \\
\bottomrule
\end{tabular*}
\end{table}

\begin{figure}
	\centering
	\includegraphics[scale=1.0]{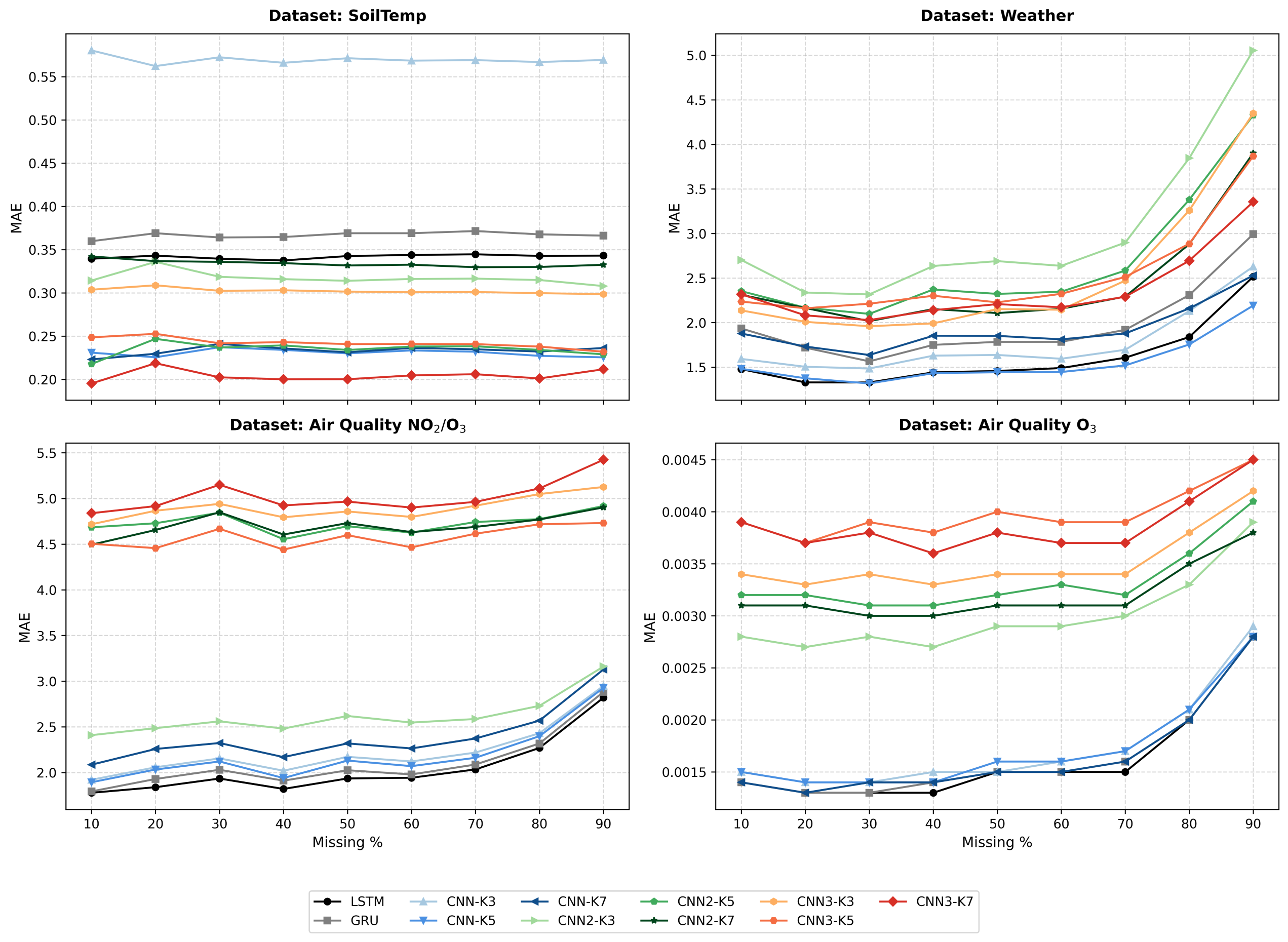}
	\caption{MAE trend across four datasets.}
  \label{mae_trend}
\end{figure}

\FloatBarrier

\section{$R^2$ Score performance comparison}

\setcounter{figure}{0}
\renewcommand{\thefigure}{\thesection\arabic{figure}}

\setcounter{table}{0}
\renewcommand{\thetable}{\thesection\arabic{table}}
\begin{table}[width=\linewidth,cols=12,pos=h]
\caption{$R^2$ across different missing data percentages ($10\%$ to $90\%$) for the SoilTemp dataset.}
\label{tab:r2_soiltemp}
\scriptsize
\begin{tabular*}{\tblwidth}{@{}CCCCCCCCCCCC@{}}
\toprule
\textbf{Missing \%} & \textbf{LSTM} & \textbf{GRU} & \textbf{CNN-K3} & \textbf{CNN-K5} & \textbf{CNN-K7} & \textbf{CNN2-K3} & \textbf{CNN2-K5} & \textbf{CNN2-K7} & \textbf{CNN3-K3} & \textbf{CNN3-K5} & \textbf{CNN3-K7}\\
\midrule
10 & 0.8318 & 0.8093 & 0.5152 & 0.9052 & 0.9169 & 0.8361 & 0.9166 & 0.8436 & 0.8481 & 0.9031 & 0.9048\\
20 & 0.8585 & 0.8345 & 0.6275 & 0.9230 & 0.9267 & 0.8465 & 0.9027 & 0.8800 & 0.8657 & 0.9114 & 0.8979\\
30 & 0.8579 & 0.8344 & 0.6094 & 0.9167 & 0.9207 & 0.8577 & 0.9171 & 0.8786 & 0.8747 & 0.9199 & 0.9135\\
40 & 0.8614 & 0.8367 & 0.6209 & 0.9190 & 0.9233 & 0.8571 & 0.9115 & 0.8811 & 0.8734 & 0.9164 & 0.9141\\
50 & 0.8627 & 0.8393 & 0.6293 & 0.9249 & 0.9279 & 0.8654 & 0.9174 & 0.8859 & 0.8778 & 0.9206 & 0.9163\\
60 & 0.8632 & 0.8398 & 0.6335 & 0.9231 & 0.9250 & 0.8635 & 0.9163 & 0.8869 & 0.8791 & 0.9222 & 0.9139\\
70 & 0.8631 & 0.8388 & 0.6355 & 0.9242 & 0.9268 & 0.8660 & 0.9171 & 0.8889 & 0.8802 & 0.9229 & 0.9138\\
80 & 0.8623 & 0.8387 & 0.6300 & 0.9244 & 0.9268 & 0.8634 & 0.9168 & 0.8864 & 0.8799 & 0.9238 & 0.9140\\
90 & 0.8624 & 0.8399 & 0.6272 & 0.9250 & 0.9258 & 0.8700 & 0.9201 & 0.8865 & 0.8852 & 0.9281 & 0.9083\\
\bottomrule
\end{tabular*}
\end{table}
\begin{table}[width=\linewidth,cols=12,pos=h] 
\caption{$R^2$ across different missing data percentages ($10\%$ to $90\%$) for the Weather dataset.}
\label{tab:r2_weather}
\scriptsize
\begin{tabular*}{\tblwidth}{@{}CCCCCCCCCCCC@{}}
\toprule
\textbf{Missing \%} & \textbf{LSTM} & \textbf{GRU} & \textbf{CNN-K3} & \textbf{CNN-K5} & \textbf{CNN-K7} & \textbf{CNN2-K3} & \textbf{CNN2-K5} & \textbf{CNN2-K7} & \textbf{CNN3-K3} & \textbf{CNN3-K5} & \textbf{CNN3-K7}\\
\midrule
10 & 0.9541 & 0.9404 & 0.9517 & 0.9549 & 0.9412 & 0.8984 & 0.9113 & 0.9197 & 0.9252 & 0.9219 & 0.9252\\
20 & 0.9630 & 0.9496 & 0.9583 & 0.9620 & 0.9476 & 0.9087 & 0.9155 & 0.9247 & 0.9306 & 0.9212 & 0.9333\\
30 & 0.9688 & 0.9602 & 0.9619 & 0.9712 & 0.9563 & 0.9071 & 0.9077 & 0.9307 & 0.9304 & 0.9122 & 0.9332\\
40 & 0.9591 & 0.9472 & 0.9526 & 0.9600 & 0.9426 & 0.8931 & 0.8848 & 0.9253 & 0.9297 & 0.9137 & 0.9318\\
50 & 0.9635 & 0.9499 & 0.9539 & 0.9641 & 0.9461 & 0.8817 & 0.8981 & 0.9279 & 0.9187 & 0.9189 & 0.9240\\
60 & 0.9577 & 0.9449 & 0.9529 & 0.9614 & 0.9436 & 0.8811 & 0.8906 & 0.9195 & 0.9166 & 0.9015 & 0.9217\\
70 & 0.9533 & 0.9390 & 0.9510 & 0.9589 & 0.9416 & 0.8671 & 0.8738 & 0.9121 & 0.9001 & 0.8949 & 0.9177\\
80 & 0.9356 & 0.9097 & 0.9192 & 0.9438 & 0.9238 & 0.7463 & 0.7974 & 0.8595 & 0.8119 & 0.8501 & 0.8799\\
90 & 0.8936 & 0.8561 & 0.8875 & 0.9188 & 0.8973 & 0.6044 & 0.6930 & 0.7541 & 0.6962 & 0.7698 & 0.8230\\
\bottomrule
\end{tabular*}
\end{table}
\begin{table}[width=\linewidth,cols=12,pos=h] 
\caption{$R^2$ across different missing data percentages ($10\%$ to $90\%$) for the $\mathrm{NO}_2/\mathrm{O}_3$ dataset.}
\label{tab:r2_no2o3}
\scriptsize
\begin{tabular*}{\tblwidth}{@{}CCCCCCCCCCCC@{}}
\toprule
\textbf{Missing \%} & \textbf{LSTM} & \textbf{GRU} & \textbf{CNN-K3} & \textbf{CNN-K5} & \textbf{CNN-K7} & \textbf{CNN2-K3} & \textbf{CNN2-K5} & \textbf{CNN2-K7} & \textbf{CNN3-K3} & \textbf{CNN3-K5} & \textbf{CNN3-K7}\\
\midrule
10 & 0.9186 & 0.9120 & 0.9029 & 0.9060 & 0.8798 & 0.8544 & 0.4987 & 0.4928 & 0.3845 & 0.5292 & 0.4124\\
20 & 0.9106 & 0.9003 & 0.8884 & 0.8920 & 0.8641 & 0.8482 & 0.5187 & 0.4942 & 0.3943 & 0.5320 & 0.4103\\
30 & 0.9027 & 0.8925 & 0.7759 & 0.8826 & 0.8585 & 0.8443 & 0.5181 & 0.4810 & 0.4005 & 0.5174 & 0.3928\\
40 & 0.9079 & 0.8979 & 0.8876 & 0.8938 & 0.8691 & 0.8409 & 0.5285 & 0.4805 & 0.4089 & 0.5282 & 0.3961\\
50 & 0.8956 & 0.8847 & 0.8677 & 0.8753 & 0.8517 & 0.8278 & 0.5034 & 0.4533 & 0.3791 & 0.4916 & 0.3851\\
60 & 0.8952 & 0.8922 & 0.8783 & 0.8834 & 0.8605 & 0.8346 & 0.5218 & 0.4825 & 0.3972 & 0.5137 & 0.4204\\
70 & 0.8950 & 0.8899 & 0.8740 & 0.8813 & 0.8563 & 0.8402 & 0.5219 & 0.4885 & 0.3900 & 0.5156 & 0.4257\\
80 & 0.8554 & 0.8508 & 0.8379 & 0.8423 & 0.8198 & 0.8117 & 0.4918 & 0.4541 & 0.3482 & 0.4740 & 0.3789\\
90 & 0.7903 & 0.7797 & 0.7749 & 0.7777 & 0.7473 & 0.7546 & 0.4660 & 0.4305 & 0.3269 & 0.4754 & 0.3248\\
\bottomrule
\end{tabular*}
\end{table}
\begin{table}[width=\linewidth,cols=12,pos=h] 
\caption{$R^2$ across different missing data percentages ($10\%$ to $90\%$) for the $\mathrm{O}_3$ dataset.}
\label{tab:r2_o3}
\scriptsize
\begin{tabular*}{\tblwidth}{@{}CCCCCCCCCCCC@{}}
\toprule
\textbf{Missing \%} & \textbf{LSTM} & \textbf{GRU} & \textbf{CNN-K3} & \textbf{CNN-K5} & \textbf{CNN-K7} & \textbf{CNN2-K3} & \textbf{CNN2-K5} & \textbf{CNN2-K7} & \textbf{CNN3-K3} & \textbf{CNN3-K5} & \textbf{CNN3-K7}\\
\midrule
10 & 0.9109 & 0.9140 & 0.9168 & 0.9091 & 0.9118 & 0.7807 & 0.7508 & 0.7626 & 0.6921 & 0.6567 & 0.5355\\
20 & 0.9305 & 0.9315 & 0.9314 & 0.9267 & 0.9297 & 0.7986 & 0.7670 & 0.7694 & 0.7356 & 0.6907 & 0.6007\\
30 & 0.9348 & 0.9357 & 0.9359 & 0.9320 & 0.9357 & 0.7910 & 0.7799 & 0.7900 & 0.7287 & 0.6670 & 0.5898\\
40 & 0.9278 & 0.9284 & 0.9281 & 0.9237 & 0.9269 & 0.7939 & 0.7750 & 0.7773 & 0.7281 & 0.6806 & 0.5957\\
50 & 0.9161 & 0.9151 & 0.9219 & 0.9138 & 0.9171 & 0.7722 & 0.7556 & 0.7571 & 0.7203 & 0.6448 & 0.5772\\
60 & 0.9068 & 0.9054 & 0.9089 & 0.9016 & 0.9038 & 0.7722 & 0.7318 & 0.7405 & 0.7167 & 0.6560 & 0.5831\\
70 & 0.9132 & 0.9101 & 0.9121 & 0.9066 & 0.9079 & 0.7748 & 0.7612 & 0.7623 & 0.7268 & 0.6622 & 0.5964\\
80 & 0.8406 & 0.8440 & 0.8467 & 0.8471 & 0.8483 & 0.7187 & 0.6825 & 0.6848 & 0.6539 & 0.6085 & 0.5194\\
90 & 0.7200 & 0.7214 & 0.7323 & 0.7421 & 0.7311 & 0.6158 & 0.6144 & 0.6329 & 0.5598 & 0.5306 & 0.4347\\
\bottomrule
\end{tabular*}
\end{table}

\begin{figure}
    \centering
    \includegraphics[scale=1.0]{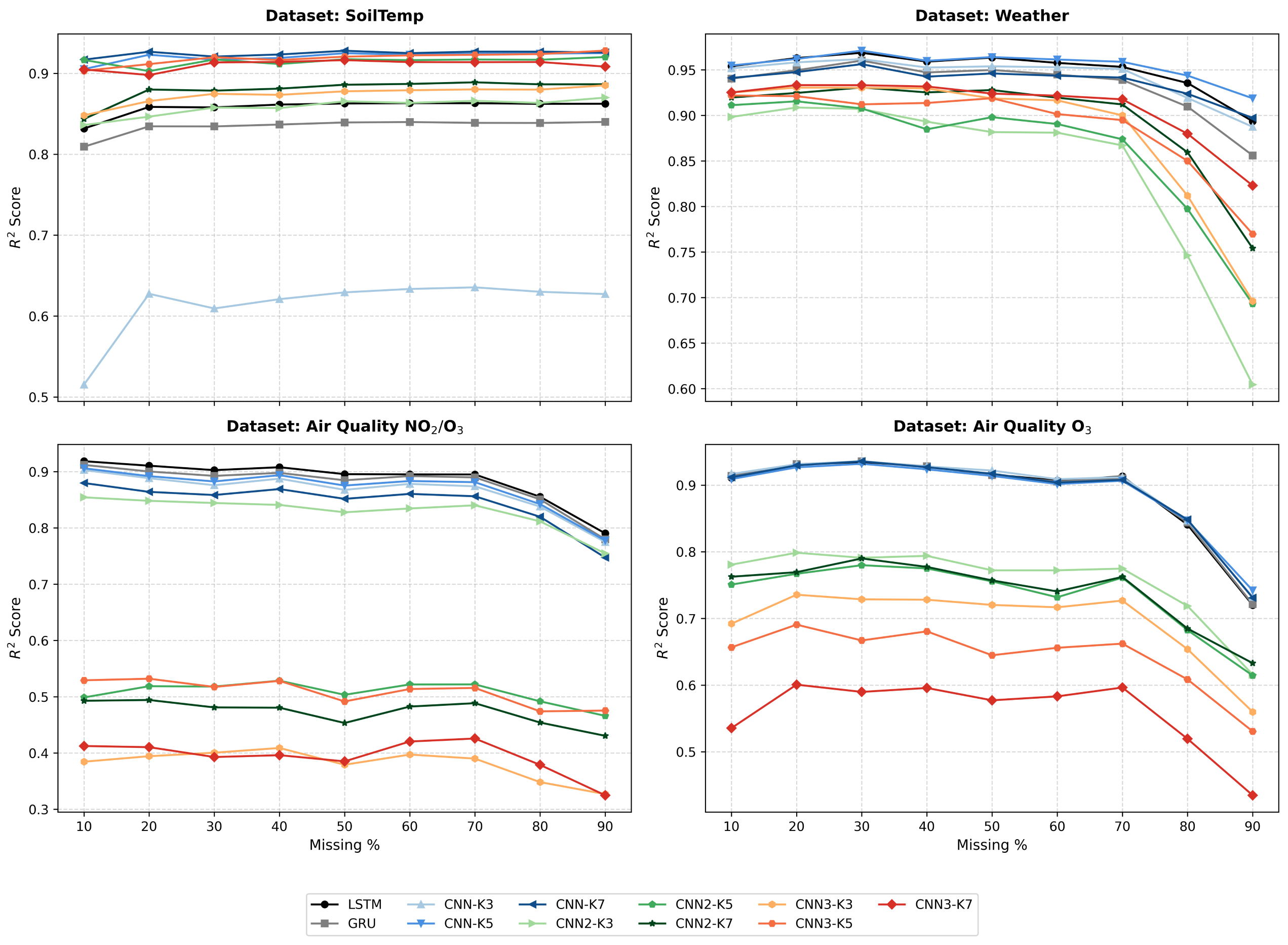}
    \caption{$R^2$ Score trend across four datasets.}
    \label{r2_trend}
\end{figure}

\FloatBarrier

\section{Supplementary Results}

\setcounter{figure}{0}
\renewcommand{\thefigure}{\thesection\arabic{figure}}

\begin{figure}
    \centering
    \includegraphics[scale=1.0]{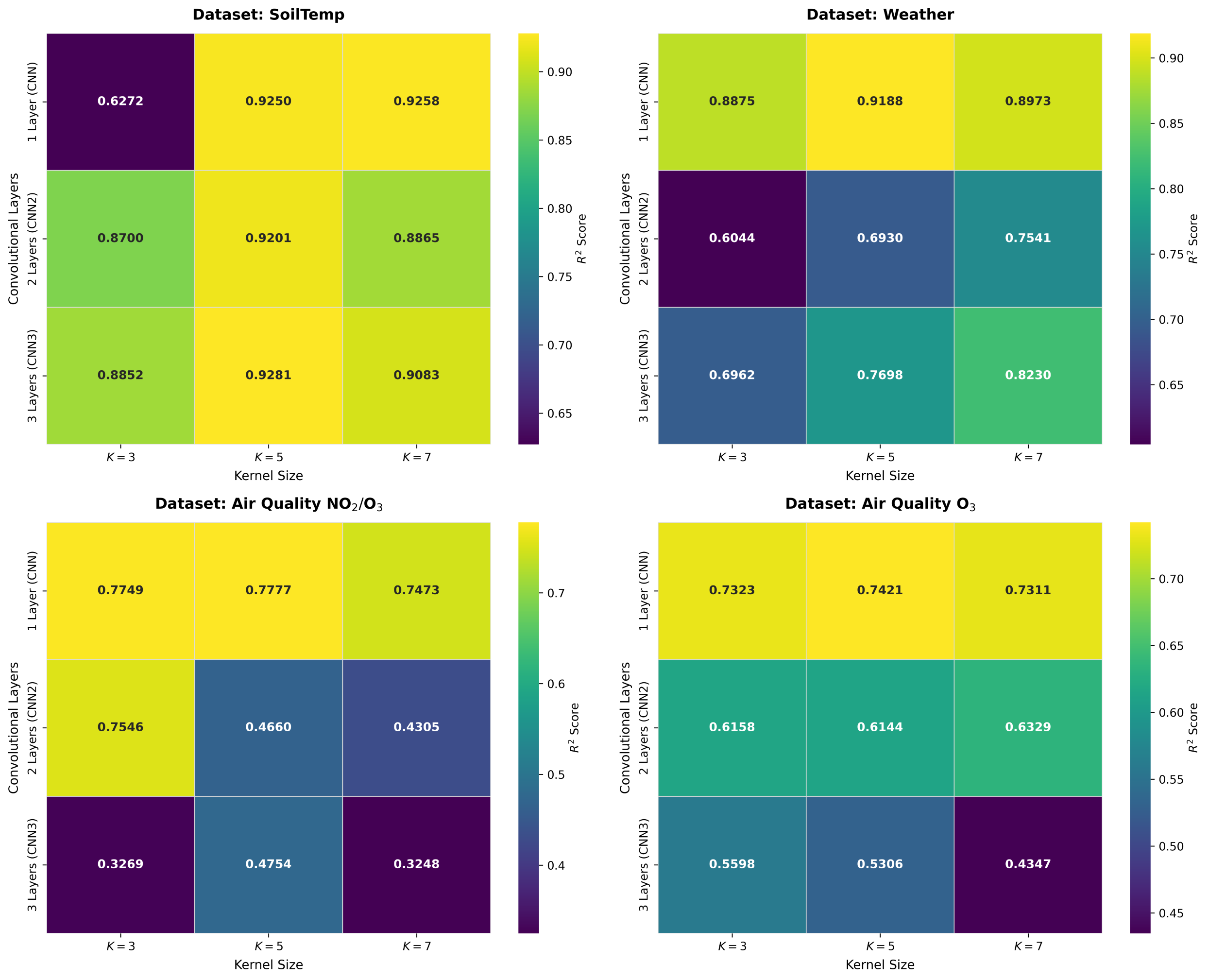}
    \caption{Ablation heatmap for $R^2$ Score at 90\% missingness level.}
    \label{ablation_hm_90}
\end{figure}

\setcounter{table}{0}
\renewcommand{\thetable}{\thesection\arabic{table}}

\begin{table}[width=0.9\linewidth,cols=9,pos=h]
\caption{Structural complexity properties of evaluated models across the four datasets.}
\label{tab:complexity_results}
\scriptsize
\begin{tabular*}{\tblwidth}{@{}LCCCCCCCC@{}}
\toprule
\textbf{Model} & \multicolumn{2}{c}{\textbf{SoilTemp}} & \multicolumn{2}{c}{\textbf{Weather}} & \multicolumn{2}{c}{\textbf{NO$_2$/O$_3$}} & \multicolumn{2}{c}{\textbf{O$_3$}} \\
\cmidrule(lr){2-3} \cmidrule(lr){4-5} \cmidrule(lr){6-7} \cmidrule(lr){8-9}
 & \textbf{Params} & \textbf{FLOPs} & \textbf{Params} & \textbf{FLOPs} & \textbf{Params} & \textbf{FLOPs} & \textbf{Params} & \textbf{FLOPs} \\
\midrule
LSTM & 166,657 & 6,035,985 & 167,937 & 6,038,545 & 167,681 & 6,038,033 & 167,169 & 6,037,009 \\
GRU & 150,273 & 6,018,321 & 151,233 & 6,020,241 & 151,041 & 6,019,857 & 150,657 & 6,019,089 \\
CNN-K3 & 125,057 & 7,493,649 & 126,017 & 7,551,249 & 125,825 & 7,539,729 & 125,441 & 7,516,689 \\
CNN-K5 & 141,953 & 8,507,409 & 143,553 & 8,603,409 & 143,233 & 8,584,209 & 142,593 & 8,545,809 \\
CNN-K7 & 158,849 & 9,521,169 & 161,089 & 9,655,569 & 160,641 & 9,628,689 & 159,745 & 9,574,929 \\
CNN2-K3 & 150,785 & 8,988,945 & 151,745 & 9,046,545 & 151,553 & 9,035,025 & 151,169 & 9,011,985 \\
CNN2-K5 & 184,065 & 10,985,745 & 185,665 & 11,081,745 & 185,345 & 11,062,545 & 184,705 & 11,024,145 \\
CNN2-K7 & 217,345 & 12,982,545 & 219,585 & 13,116,945 & 219,137 & 13,090,065 & 218,241 & 13,036,305 \\
CNN3-K3 & 176,001 & 10,475,793 & 176,961 & 10,533,393 & 176,769 & 10,521,873 & 176,385 & 10,498,833 \\
CNN3-K5 & 225,665 & 13,455,633 & 227,265 & 13,551,633 & 226,945 & 13,532,433 & 226,305 & 13,494,033 \\
CNN3-K7 & 275,329 & 16,435,473 & 277,569 & 16,569,873 & 277,121 & 16,542,993 & 276,225 & 16,489,233 \\
\bottomrule
\end{tabular*}
\end{table}

\begin{figure}
    \centering
    \includegraphics[scale=1.0]{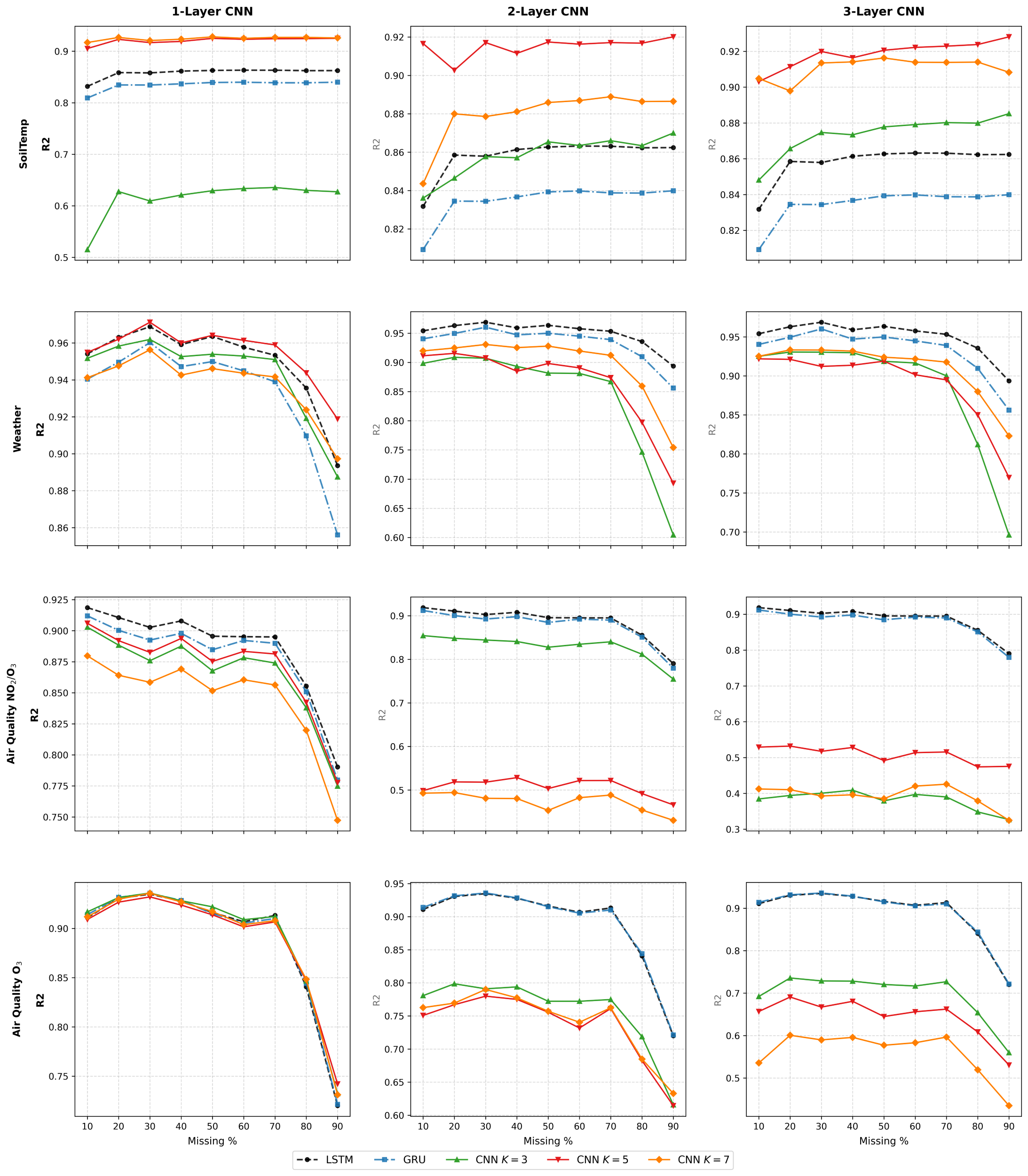}
    \caption{Kernel sensitivity trend compared to baselines for $R^2$ Score.}
    \label{kernel_r2}
\end{figure}

\FloatBarrier

\bibliographystyle{cas-model2-names}

\bibliography{references}

@Article{R5,
  author  = {Decorte, Thomas and Mortier, Steven and Lembrechts, Jonas J. and Meysman, Filip J. R. and Latré, Steven and Mannens, Erik and Verdonck, Tim},
  title   = {Missing value imputation of wireless sensor data for environmental monitoring},
  journal = {Sensors},
  volume  = {24},
  number  = {8},
  year    = {2024}
}

@Article{R6,
  author  = {Okafor, Nwamaka U. and Delaney, Declan T.},
  title   = {Missing data imputation on {IoT} sensor networks: implications for on-site sensor calibration},
  journal = {IEEE Sensors Journal},
  volume  = {21},
  number  = {20},
  pages   = {22833-22845},
  year    = {2021}
}

@Article{R22,
  author  = {Tsoulos, Ioannis and Charilogis, Vasilis and Tsalikakis, Dimitrios},
  title   = {Train neural networks with a hybrid method that incorporates a novel simulated annealing procedure},
  journal = {AppliedMath},
  volume  = {4},
  pages   = {1143-1161},
  year    = {2024}
}

@Conference{R23,
  author    = {Haibin, Chen and Yongliang, Huang},
  title     = {A hybrid {LSTM} and decision tree model: a novel machine learning architecture for complex data classification},
  booktitle = {IEEE International Conference on Sensors, Electronics and Computer Engineering (ICSECE)},
  pages     = {1441-1446},
  year      = {2023}
}

@Conference{R26,
  author    = {Vaswani, Ashish and Shazeer, Noam and Parmar, Niki and Uszkoreit, Jakob and Jones, Llion and Gomez, Aidan N. and Kaiser, {\L}ukasz and Polosukhin, Illia},
  title     = {Attention is all you need},
  booktitle = {Advances in Neural Information Processing Systems},
  volume    = {30},
  publisher = {Curran Associates, Inc.},
  pages     = {5998-6008},
  year      = {2017}
}

@Conference{R31,
  author    = {Dagtekin, Onatkut and Dethlefs, Nina},
  title     = {Imputation of partially observed water quality data using self-attention {LSTM}},
  booktitle = {2022 International Joint Conference on Neural Networks (IJCNN)},
  pages     = {1-8},
  year      = {2022}
}

@Article{LSTM,
  author  = {Hochreiter, Sepp and Schmidhuber, Jürgen},
  title   = {Long short-term memory},
  journal = {Neural Computation},
  volume  = {9},
  number  = {8},
  pages   = {1735-1780},
  year    = {1997}
}

@Article{R32,
  author  = {Feinberg, S. and Williams, R. and Hagler, G. S. W. and Rickard, J. and Brown, R. and Garver, D. and Harshfield, G. and Stauffer, P. and Mattson, E. and Judge, R. and Garvey, S.},
  title   = {Long-term evaluation of air sensor technology under ambient conditions in {Denver, Colorado}},
  journal = {Atmospheric Measurement Techniques},
  volume  = {11},
  number  = {8},
  pages   = {4605-4615},
  year    = {2018}
}

@Article{R33,
  author  = {Shang, Qian and Tang, Yujie and Yin, Liang},
  title   = {A hybrid model for missing traffic flow data imputation based on clustering and attention mechanism optimizing {LSTM} and {AdaBoost}},
  journal = {Scientific Reports},
  volume  = {14},
  pages   = {26473},
  year    = {2024}
}

@Misc{R35,
  author = {{EDG EPA}},
  title  = {{EPA} Environmental Dataset Gateway},
  year   = {2025},
  note   = {Accessed: 11 November 2025},
  url    = {https://edg.epa.gov}
}

@Conference{IDEAL_self,
  author    = {Laeeq, Ammara and Adeel, Usman and Li, Jie and Starkey, Eleanor},
  title     = {A hybrid {LSTM}-attention approach for missing data imputation in {IoT} time series},
  booktitle = {Intelligent Data Engineering and Automated Learning -- IDEAL 2025},
  publisher = {Springer Nature Switzerland},
  pages     = {301-312},
  year      = {2026}
}

@Conference{R37,
  author    = {Cao, Wei and Wang, Dong and Li, Jian and Zhou, Hao and Li, Yitan and Li, Lei},
  title     = {{BRITS}: bidirectional recurrent imputation for time series},
  booktitle = {Proceedings of the 32nd International Conference on Neural Information Processing Systems},
  publisher = {Curran Associates Inc.},
  pages     = {6776-6786},
  series    = {NIPS'18},
  year      = {2018}
}

@Article{R38,
  author  = {Zheng, Yu and Capra, Licia and Wolfson, Ouri and Yang, Hai},
  title   = {Urban computing: concepts, methodologies, and applications},
  journal = {ACM Transactions on Intelligent Systems and Technology},
  volume  = {5},
  number  = {3},
  pages   = {38},
  year    = {2014}
}

@Article{R39,
  author  = {Ni, Jia and Chen, Bin and Chen, Chao and Tian, Haolin and Liu, Siping and Liu, Jiwei and Han, Weihua and Lv, Tao},
  title   = {A survey on theories and applications for self-driving cars based on deep learning methods},
  journal = {IEEE Access},
  volume  = {8},
  pages   = {192131-192150},
  year    = {2020}
}

@Article{R40,
  author  = {Zhang, Shichao and Xu, Mingzhu and Huang, Youlong and Zhang, Xiao and Zheng, Jie},
  title   = {Deep learning for missing data imputation in {IoT}},
  journal = {Future Generation Computer Systems},
  volume  = {115},
  pages   = {488-498},
  year    = {2021}
}

@Book{R41,
  author    = {Little, Roderick J. A. and Rubin, Donald B.},
  title     = {Statistical Analysis with Missing Data},
  edition   = {3},
  publisher = {Wiley},
  address   = {Hoboken, NJ, USA},
  year      = {2019}
}

@Conference{R42,
  author    = {Ghahramani, Zoubin and Jordan, Michael I.},
  title     = {Supervised learning from incomplete data via an {EM} approach},
  booktitle = {Advances in Neural Information Processing Systems},
  volume    = {6},
  publisher = {Morgan Kaufmann},
  pages     = {120-127},
  year      = {1994}
}

@Article{R43,
  author  = {Kalman, Rudolf E.},
  title   = {A new approach to linear filtering and prediction problems},
  journal = {Journal of Basic Engineering},
  volume  = {82},
  number  = {1},
  pages   = {35-45},
  year    = {1960}
}

@Article{R44,
  author  = {Troyanskaya, Olga and Cantor, Michael and Sherlock, Gavin and Brown, Pat and Hastie, Trevor and Tibshirani, Robert and Botstein, David and Altman, Russ B.},
  title   = {Missing value estimation methods for {DNA} microarrays},
  journal = {Bioinformatics},
  volume  = {17},
  number  = {6},
  pages   = {520-525},
  year    = {2001}
}

@Conference{R45,
  author    = {Chen, Tianqi and Guestrin, Carlos},
  title     = {{XGBoost}: a scalable tree boosting system},
  booktitle = {Proceedings of the 22nd ACM SIGKDD International Conference on Knowledge Discovery and Data Mining},
  publisher = {ACM},
  pages     = {785-794},
  year      = {2016}
}

@Conference{R46,
  author    = {Cho, Kyunghyun and van Merrienboer, Bart and Gulcehre, Caglar and Bahdanau, Dzmitry and Bougares, Fethi and Schwenk, Holger and Bengio, Yoshua},
  title     = {Learning phrase representations using {RNN} encoder--decoder for statistical machine translation},
  booktitle = {Proceedings of the 2014 Conference on Empirical Methods in Natural Language Processing (EMNLP)},
  publisher = {Association for Computational Linguistics},
  pages     = {1724-1734},
  year      = {2014}
}

@Article{R47,
  author  = {Karim, Fazle and Majumdar, Somshubra and Darabi, Houshang and Chen, Shun},
  title   = {{LSTM} fully convolutional networks for time series classification},
  journal = {IEEE Access},
  volume  = {6},
  pages   = {1662-1669},
  year    = {2018}
}

@Article{R48,
  author  = {Che, Zhengping and Purushotham, Sanjay and Cho, Kyunghyun and Sontag, David and Liu, Yan},
  title   = {Recurrent neural networks for multivariate time series with missing values},
  journal = {Scientific Reports},
  volume  = {8},
  pages   = {6085},
  year    = {2018}
}

@Article{R49,
  author  = {Ismail Fawaz, Hassan and Forestier, Germain and Weber, Jonathan and Idoumghar, Lhassane and Muller, Pierre-Alain},
  title   = {Deep learning for time series classification: a review},
  journal = {Data Mining and Knowledge Discovery},
  volume  = {33},
  number  = {4},
  pages   = {917-963},
  year    = {2019}
}

@Conference{R50,
  author    = {Wang, Zhiguang and Yan, Weizhong and Oates, Tim},
  title     = {Time series classification from scratch with deep neural networks: a strong baseline},
  booktitle = {2017 International Joint Conference on Neural Networks (IJCNN)},
  publisher = {IEEE},
  pages     = {1578-1585},
  year      = {2017}
}

@Conference{R51,
  author    = {Luo, Yonghong and Cai, Xiangrui and Zhang, Ying and Xu, Jun and Yuan, Xiaojie},
  title     = {Multivariate time series imputation with generative adversarial networks},
  booktitle = {Advances in Neural Information Processing Systems},
  volume    = {31},
  publisher = {Curran Associates, Inc.},
  pages     = {1596-1607},
  year      = {2018}
}

@Article{R52,
  author  = {Li, Hao and Jin, Qibin and Sun, Wei and Li, Jian},
  title   = {Enhancing time series prediction with attention mechanisms},
  journal = {IEEE Access},
  volume  = {7},
  pages   = {171930-171939},
  year    = {2019}
}

@Conference{R53,
  author    = {Lai, Guokun and Chang, Wei-Cheng and Yang, Yiming and Liu, Hanxiao},
  title     = {Modeling long- and short-term temporal patterns with deep neural networks},
  booktitle = {The 41st International ACM SIGIR Conference on Research and Development in Information Retrieval},
  publisher = {ACM},
  pages     = {95-104},
  year      = {2018}
}

@Conference{R54,
  author    = {Zhou, Haoyi and Zhang, Shanghang and Peng, Jieqi and Zhang, Shuai and Li, Jianxin and Xiong, Hui and Zhang, Wan},
  title     = {Informer: beyond efficient transformer for long sequence time-series forecasting},
  booktitle = {Proceedings of the 35th AAAI Conference on Artificial Intelligence},
  publisher = {AAAI Press},
  pages     = {11106-11115},
  year      = {2021}
}

@Conference{R55,
  author    = {Wu, Haixu and Xu, Jiehui and Wang, Jianmin and Long, Mingsheng},
  title     = {Autoformer: decomposition transformers with auto-correlation for long-term series forecasting},
  booktitle = {Advances in Neural Information Processing Systems},
  volume    = {34},
  publisher = {Curran Associates, Inc.},
  pages     = {22419-22430},
  year      = {2021}
}

@Article{MAKE_self,
  author  = {Laeeq, Ammara and Li, Jie and Adeel, Usman},
  title   = {A hybrid {LSTM}--attention model for multivariate time series imputation: evaluation on environmental datasets},
  journal = {Machine Learning and Knowledge Extraction},
  volume  = {8},
  pages   = {18},
  year    = {2026},
  doi     = {10.3390/make8010018}
}

@Conference{R56GPUvar,
  author  = {Gundersen, Odd, Erik and Kjensmo, Sigbjørn},
  title   = {State of the art: Reproducibility in artificial intelligence},
  booktitle = {Proceedings of the AAAI Conference on Artificial Intelligence},
  volume  = {32},
  number  = {1},
  year    = {2018}
}

@article{R57whaid2022iot_smartcities,
  author  = {Whaiduzzaman, M. and Barros, A. and Chanda, M. and Barman, S. and Sultana, T. and Rahman, M. S. and Roy, S. and Fidge, C.},
  title   = {A Review of Emerging Technologies for IoT-Based Smart Cities},
  journal = {Sensors},
  year    = {2022},
  volume  = {22},
  number  = {23},
  pages   = {9271},
  doi     = {10.3390/s22239271}
}

@article{R58karkouch2016dataquality_iot,
  author  = {Karkouch, A. and Mousannif, H. and Al Moatassime, H. and Noel, T.},
  title   = {Data Quality in Internet of Things: A State-of-the-Art Survey},
  journal = {Journal of Network and Computer Applications},
  year    = {2016},
  volume  = {73},
  pages   = {57--81}
}

@article{R59_CHEN2022_info_sci,
title = {Combining attention with spectrum to handle missing values on time series data without imputation},
journal = {Information Sciences},
volume = {609},
pages = {1271-1287},
year = {2022},
author = {Chen, Yen-Pin and Huang, Chien-Hua and Lo, Yuan-Hsun and Chen, Yi-Ying and Lai, Feipei}
}

@article{R60_KHAN2022_info_sci,
title = {Handling missing data through deep convolutional neural network},
journal = {Information Sciences},
volume = {595},
pages = {278-293},
year = {2022},
author = {Khan, Hufsa and Wang, Xizhao and Liu, Han}
}

@article{R61_SHI2021_info_sci,
title = {Deep dynamic imputation of clinical time series for mortality prediction},
journal = {Information Sciences},
volume = {579},
pages = {607-622},
year = {2021},
author = {Shi, Zhenkun and Wang, Sen and Yue, Lin and Pang, Lixin and Zuo, Xianglin and Zuo, Wanli and Li, Xue}
}






\end{document}